\documentclass[10pt,twocolumn,letterpaper]{article}

\PassOptionsToPackage{table}{xcolor}
\usepackage[pagenumbers]{cvpr}

\usepackage{xcolor}
\usepackage{soul}
\sethlcolor{yellow}
\usepackage{cuted}
\usepackage{caption}

\usepackage{booktabs}
\usepackage{amssymb}
\usepackage{marvosym}

\usepackage{microtype}

\definecolor{cvprblue}{rgb}{0.21,0.49,0.74}
\usepackage[pagebackref,breaklinks,colorlinks,allcolors=cvprblue]{hyperref}
\hypersetup{
    pdftitle={Seen2Map: Generative 3D Scene Priors for Active Mapping},
    pdfauthor={Jiahui Zhang, Feng Qiao, M. Usman Rafique, Yu Zhang}
}

\def\confName{CVPR}
\def\confYear{2027}

\title{Seen2Map: Generative 3D Scene Priors for Active Mapping}

\author{%
Jiahui Zhang\textsuperscript{1}\quad
Feng Qiao\textsuperscript{2}\quad
M. Usman Rafique\textsuperscript{3}\quad
Yu Zhang\textsuperscript{1}\thanks{Correspondence to: Yu Zhang
({\texttt{yzhang@boisestate.edu}})}\\[0.35em]
{\normalsize \textsuperscript{1}Boise State University\quad
\textsuperscript{2}Washington University in St. Louis\quad
\normalsize \textsuperscript{3}Zoox, Inc.}\\[0.35em]
{\normalsize\url{https://seen2map.github.io}}
}

\begin{document}
\begingroup
\makeatletter
\renewcommand{\@fnsymbol}[1]{\Letter}
\makeatother
\maketitle
\endgroup

\begin{strip}
    \vspace*{-42pt}
    \centering
    \includegraphics[width=1.0\textwidth]{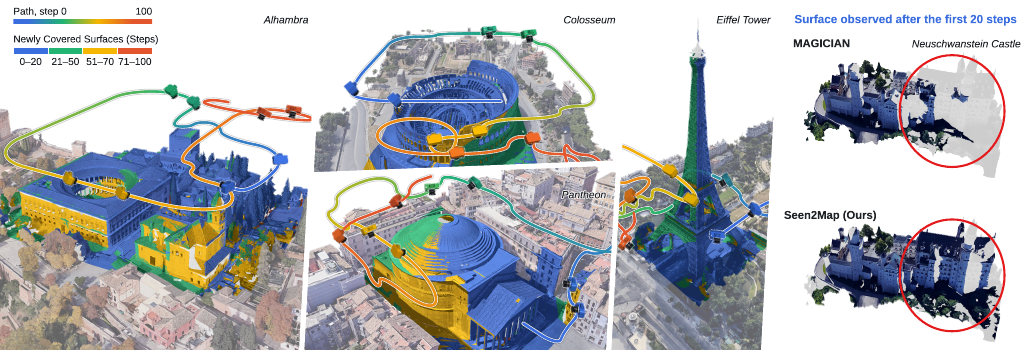}
    \captionof{figure}{
        \textbf{Rapid early-stage active 3D mapping with Seen2Map.} Leveraging generative 3D scene priors, Seen2Map anticipates unseen geometry from sparse observations to select informative viewpoints early in exploration. Across diverse scenes, 100-step trajectories and surfaces colored by discovery step show that Seen2Map captures most primary structures within steps 0--20 (blue) and 21--50 (green), leaving only fine occluded details for later steps (51--70, yellow; 71--100, red). Rightmost panels compare 20-step surface coverage, with red circles highlighting regions newly uncovered by Seen2Map over the baseline.
    }
    \label{fig:teaser}
\end{strip}

\begin{abstract}
Active 3D mapping aims to reconstruct an unknown environment efficiently within a limited movement budget. Existing methods rely on deterministic occupancy predictors that smooth over ambiguous unseen geometry, requiring slow and exhaustive trajectory search to compensate for imprecise predictions during early exploration. We present \textbf{Seen2Map}, a framework that improves both exploration performance and efficiency by leveraging generative 3D scene priors for viewpoint selection. Instead of decoding dense 3D volumes for every candidate action, Seen2Map encodes the partial 3D map into a shared 3D latent representation and projects these features along candidate viewing frustums to generate only the visible surfaces relevant to coverage evaluation. By conditioning a rectified-flow model on current map visibility, our approach preserves verified free space and known surfaces while generating plausible 3D surfaces strictly within unobserved regions. Using these generated surfaces, our planner scores consecutive candidate viewpoints by their combined new coverage, selecting complementary moves without costly search. Experiments on indoor and outdoor benchmarks show that Seen2Map outperforms state-of-the-art methods with large gains in early exploration, higher final coverage, and substantially faster online planning.
\end{abstract}
    
\section{Introduction}
\label{sec:intro}

In active 3D mapping, an agent incrementally builds a scene model by choosing a sequence of camera viewpoints that maximizes newly observed surfaces within a movement budget~\cite{yamauchi1997frontier, li2026magician}. Because the true scene geometry is unavailable during exploration, choosing where to move next requires anticipating what lies in the unobserved regions of the current map. This is particularly challenging in the early stages of mapping, when sparse observations leave most of the scene occluded, yet early viewpoint choices largely determine how quickly the main structure is uncovered.

Existing active mapping methods tackle this problem through deterministic occupancy prediction: SCONE~\cite{guedon2022scone} and MACARONS~\cite{guedon2023macarons} regress pointwise occupancy probabilities for single-view selection, while NextBestPath~\cite{li2025nextbestpath} and MAGICIAN~\cite{li2026magician} extend predicted occupancy, such as Imagined Gaussians, to long-horizon trajectory planning. However, because many different 3D structures could lie behind an occlusion, deterministic predictors average these structures together and produce blurry geometry estimates. Under sparse early observations, such imprecise predictions provide weak guidance for viewpoint selection, forcing planners like MAGICIAN~\cite{li2026magician} to compensate by evaluating hundreds of candidate views via beam search~\cite{xu2009learning} at every step.

Meanwhile, generative 3D scene completion models~\cite{cheng2023sdfusion,meng2026seen2scene,ngo2026volfill} have shown that diffusion and flow-matching frameworks can learn strong structural priors from partial 3D scans and predict sharp unseen structures. However, directly applying full-scene 3D generation to active mapping is impractical. Decoding a dense 3D voxel grid wastes computation on occluded or back-facing regions that a candidate camera cannot even see, whereas evaluating a viewpoint only requires the first surfaces visible within its viewing frustum. Furthermore, generative predictions for viewpoint planning must strictly preserve the free space and surfaces already verified by previous sensor measurements.

In this paper, we present \textbf{Seen2Map}, an active mapping framework that uses a generative 3D prior to predict unseen surfaces and evaluate candidate viewpoints by the new geometry they reveal. Rather than reconstructing a complete 3D volume for every candidate action, Seen2Map generates only the visible surfaces within each candidate viewing frustum while preserving all previously measured geometry. Specifically, we periodically encode the partial truncated signed distance field (TSDF) map into a shared 3D latent representation and project these features along candidate viewing frustums to provide global 3D context without dense decoding. Conditioned on these projected features and explicit TSDF visibility cues from the current map, a rectified-flow model~\cite{liu2022flow,lipman2022flow} keeps verified free space and known surfaces fixed while generating new surface predictions strictly within unobserved ray intervals.

To turn these predictions into exploration decisions, our planner back-projects them into 3D to identify the new scene surfaces each candidate view would uncover. Instead of greedy single-view selection, the planner evaluates consecutive candidate viewpoints by the spatial union of their newly covered 3D surfaces, which counts overlapping regions only once and favors complementary moves. When multiple predictions are drawn for reliability, we compute this 3D union on each prediction independently before averaging the resulting coverage scores, avoiding the geometric blurring of averaging 3D structures directly. At each step, the agent executes the first viewpoint of the best sequence, updates the TSDF map with the real depth measurement, and replans.

By predicting unseen 3D surfaces even from sparse initial views, Seen2Map guides exploration effectively without heavy trajectory search. We evaluate Seen2Map on indoor Matterport3D~\cite{chang2017matterport3d} and outdoor Macarons++~\cite{li2026magician}, where it surpasses state-of-the-art methods in surface coverage across the entire exploration budget, improving final indoor coverage by 38.5\% over the strongest baseline. Compared with MAGICIAN~\cite{li2026magician} on Macarons++, Seen2Map improves AUC@20 by 44.0\%, evaluates $16\times$ fewer candidate viewpoints per step, and reaches 80\% surface coverage $2.4\times$ faster.

Our contributions can be summarized as:
\begin{itemize}
    \item \textbf{Frustum-Guided 3D Prior Projection.}
    We encode the partial TSDF map into a shared 3D latent volume and project this prior along candidate viewing frustums, avoiding dense 3D decoding while focusing generation on visible surfaces.

    \item \textbf{Map-Constrained Flow Matching for Unobserved Regions.}
    We ground the generative prior in acquired measurements by conditioning a rectified-flow model on explicit TSDF intervals, locking verified free space and known surfaces while predicting new 3D surface intersections strictly within unobserved segments.

    \item \textbf{Joint-Coverage Generative Replanning.}
    We introduce a closed-loop replanning strategy that evaluates the spatial union of newly covered 3D surfaces across consecutive viewpoints from generated 3D surfaces, substantially reducing both viewpoint evaluation cost and overall planning time.
\end{itemize}

\section{Related Work}
\label{sec:related_work}

\noindent\textbf{Active 3D Mapping and Viewpoint Planning.}
Active 3D mapping aims to select informative viewpoints and trajectories for efficiently exploring and reconstructing unknown environments. Early methods investigated next-best-view selection and frontier-based exploration~\cite{yamauchi1997frontier, li2026magician}, followed by receding-horizon and hierarchical planning~\cite{bircher2016receding,cao2021tare}. Recent work also considers information-aware path planning for active reconstruction~\cite{jiang2025multimodal}.

Learning-based methods further exploit predictions of unobserved geometry to guide viewpoint selection. SCONE~\cite{guedon2022scone} estimates expected surface coverage from predicted occupancy and visibility, while MACARONS~\cite{guedon2023macarons} learns occupancy and coverage through online RGB self-supervision. Other approaches evaluate viewpoints through radiance-field uncertainty, Fisher information, and geometric or learned uncertainty~\cite{pan2022activenerf,jiang2024fisherrf,feng2024naruto,zhang2026peering,zhu2026bayesian}. CONVERGE~\cite{chen2026coverage} derives a coverage criterion from approximate Fisher information, while learned policies and reconstruction- or language-guided methods extend viewpoint planning across diverse settings~\cite{chen2024gennbv,chen2025gleam,xu2026area3d}.

\smallskip
\noindent\textbf{Trajectory Planning in Active Mapping.}
Beyond individual viewpoint selection, trajectory-level planning considers information acquisition over multiple actions. NextBestPath~\cite{li2025nextbestpath} predicts coverage gains and obstacle information for long-term exploration, while MAGICIAN~\cite{li2026magician} uses Imagined Gaussians and beam search to plan candidate trajectories. Gaussian-based active reconstruction methods further integrate viewpoint evaluation with exploration and motion planning~\cite{jin2024gs,xu2025hgs,li2025activesplat,xie2026plangs,chen2025activegamer}. Related approaches also explore graph-based planning, uncertainty-aware navigation, and ergodic trajectory optimization~\cite{li2026activepolicy,li2026active3d,zheng2026trace}.

\smallskip
\noindent\textbf{Generative 3D Scene Completion.}
Inferring missing geometry from partial observations has been studied using implicit representations and learned volumetric priors~\cite{park2019deepsdf,mescheder2019occupancy,li2023voxformer,cheng2023sdfusion}. Recent generative methods extend these ideas to scene synthesis, large-scale 3D completion, and LiDAR generation through diffusion-based modeling~\cite{tang2024diffuscene,meng2025lt3sd,bokhovkin2025scenefactor,nunes2024scaling,zhang2025distilling,xu2026patchscene}. Generative priors have also been applied to completing occluded or incomplete scenes~\cite{weber2024nerfiller,meng2026seen2scene,ngo2026volfill}.

Novel-view rendering with neural radiance fields and Gaussian representations~\cite{mildenhall2021nerf,kerbl20233d} has motivated camera-conditioned generative prediction. Recent methods synthesize unseen views using geometric and camera-pose conditioning~\cite{cao2025mvgenmaster,li2025nvcomposer,ren2025gen3c,szymanowicz2026lagernvs}, while SceneCompleter~\cite{chen2025scenecompleter}, MVGD~\cite{guizilini2025zero}, and RnG~\cite{xiang2026rng} extend generation to RGB-D observations and scene geometry. Building on these advances, Seen2Map generates candidate-conditioned first-surface depth predictions from a partial TSDF and uses them to evaluate joint novel-surface coverage for closed-loop active mapping.

\begin{figure*}[t]
    \centering
    \includegraphics[width=1.0\textwidth]{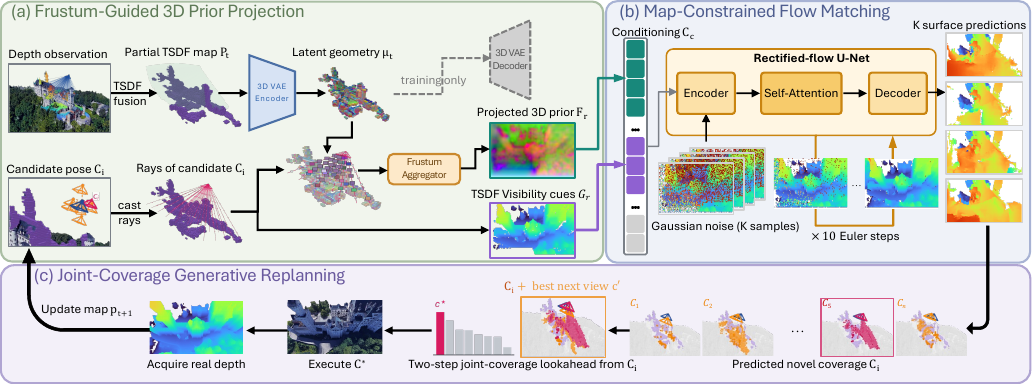}
    \caption{\textbf{Seen2Map architecture overview.}
    (a) \textit{Frustum-Guided 3D Prior Projection} encodes the partial TSDF map $P_t$ into a 3D latent representation $\mu_t$ and projects rays from each candidate pose $C_i$ to extract a 3D prior $F_r$ and visibility cues $G_r$.
    (b) \textit{Map-Constrained Flow Matching} conditions a rectified-flow U-Net on $C_c$ to map $K$ Gaussian noise samples over $10$ Euler steps into $K$ map-consistent first-surface depth predictions.
    (c) \textit{Joint-Coverage Generative Replanning} evaluates two-step joint novel-surface coverage, executes the best first action $c^*$, and updates the map to $P_{t+1}$ with the acquired real depth observation.}
    \label{fig:framework}
\end{figure*}

\begingroup
\setlength{\abovedisplayskip}{6.75pt plus 1pt minus 2pt}
\setlength{\belowdisplayskip}{6.75pt plus 1pt minus 2pt}
\setlength{\abovedisplayshortskip}{0pt plus 1pt}
\setlength{\belowdisplayshortskip}{4pt plus 1pt minus 1pt}
\section{Method}
\label{sec:method}

\subsection{Problem Formulation and Overview}
\label{sec:problem_formulation}

We consider active 3D mapping with a mobile agent that acquires depth measurements to maximize scene surface coverage under a limited step budget. At exploration step $t$, the agent integrates all previously acquired depth measurements into a partial truncated signed distance field (TSDF) map $P_t$, which partitions the mapping domain into observed surfaces, verified free space, and unobserved regions. Given a set of feasible candidate camera poses
\begin{equation}
    \mathcal{C}_t = \{c_t^{(i)}\}_{i=1}^{N_t},
    \label{eq:candidate_poses}
\end{equation}
the agent must evaluate the unseen 3D surfaces that each candidate pose is likely to reveal. From any fixed camera pose $c$, the observable 3D structure of the scene is fully determined by the first-surface intersections $D$ along its viewing frustum, including rays that do not intersect a surface within the sensor range. Because unobserved regions admit multiple plausible 3D continuations, we leverage a learned generative 3D scene prior $p_\theta(D\mid P_t,c)$ and draw $K$ stochastic surface predictions per candidate view:
\begin{equation}
    \hat{D}_t^{(k)}(c) \sim p_\theta(D\mid P_t,c),
    \quad k=1,\ldots,K.
    \label{eq:future_depth_sampling}
\end{equation}

As illustrated in \cref{fig:framework}, \textbf{Seen2Map} operates in three stages at each planning step. First, Frustum-Guided 3D Prior Projection uses a 3D variational autoencoder (VAE)~\cite{kingma2013auto} to encode the partial map $P_t$ into a shared 3D latent volume, which is periodically refreshed during exploration and projected along the viewing frustum of each candidate pose to extract global 3D context without full-scene decoding (\cref{sec:frustum_projection}). Second, Map-Constrained Flow Matching uses a rectified-flow model~\cite{liu2022flow,lipman2022flow} conditioned on these frustum-projected features and TSDF visibility cues to generate plausible new 3D surface intersections strictly within unobserved ray intervals (\cref{sec:map_constrained_flow}). This design focuses generation on the unobserved first surfaces that govern a viewpoint's coverage gain, avoiding the computational overhead of completing the entire 3D scene. Third, Joint-Coverage Generative Replanning back-projects generated first-surface predictions into 3D and filters out previously observed surfaces to construct novel-surface coverage sets. It evaluates the spatial union of predicted novel-surface coverage across consecutive viewpoints, executes the first action of the best sequence, and updates $P_{t+1}$ with the real sensor measurement (\cref{sec:coverage_aware_planning}).

\subsection{Frustum-Guided 3D Prior Projection}
\label{sec:frustum_projection}

\noindent\textbf{Shared 3D Scene Prior Encoding.}
Following visibility-aware 3D scene completion~\cite{meng2026seen2scene}, we represent the partial TSDF map $P_t$ in 3D space while explicitly distinguishing observed surfaces, verified free space, and unobserved regions. For efficient 3D encoding, we aggregate the voxel grid into blocks of $4^3$ voxels to form a three-channel volumetric input $X_t$ comprising normalized signed distance, observed-surface ratio, and free-space ratio, paired with a spatial validity mask $M_t$ that excludes padded or out-of-bounds blocks. At each latent refresh, a 3D VAE encoder maps this partial volume into a latent geometric distribution:
\begin{equation}
    (\mu_t,\log\sigma_t^2)=E_\phi(X_t,M_t).
    \label{eq:latent_geometry_encoding}
\end{equation}
During exploration, the 3D encoder refreshes the latent representation every 10 exploration steps in our default configuration, and the most recently encoded latent mean volume $\mu_t$ is reused across candidate viewpoints and intermediate exploration steps. This reduces repeated 3D encoding and maintains a shared geometric context for future surface prediction. The 3D VAE decoder is used solely during training to supervise 3D geometric representation learning (\cref{sec:training_objectives}) and is discarded at inference, avoiding dense volumetric decoding.

\smallskip
\noindent\textbf{Frustum Feature Projection and Visibility Cues.}
To query the 3D scene prior for a candidate pose $c\in\mathcal{C}_t$, we cast camera rays through the mapping domain and sample 3D points $\mathbf{p}_{r,j}=\mathbf{o}_{c}+s_j\mathbf{d}_r$ along each ray $r$, where $\mathbf{o}_c$ is the camera center, $\mathbf{d}_r$ is the unit ray direction, and $s_j$ denotes a sampling distance within the valid sensor range. Latent features are queried at $\mathbf{p}_{r,j}$ via trilinear interpolation of $\mu_t$ and aggregated along each ray by a 1D convolutional Frustum Aggregator, yielding a projected 3D prior feature map $F_r$. In parallel, we extract explicit TSDF visibility cues $G_r$ directly from $P_t$ along the same rays, recording known-surface depth, the extent and distribution of verified free space and unobserved intervals, and ray orientation. Concatenating $F_r$, $G_r$, and a binary ray-validity mask produces the view-aligned conditioning map $C_c$.
\subsection{Map-Constrained Flow Matching}
\label{sec:map_constrained_flow}
\noindent\textbf{Unobserved-Interval Surface Representation.}
Directly generating unconstrained depth values across an entire ray risks placing spurious surfaces inside verified free space or overwriting surfaces already observed in $P_t$. We therefore formulate candidate-conditioned future observation prediction as map-constrained first-surface generation, predicting whether and where new surface intersections occur within unknown ray intervals while preserving all known TSDF states. Let $n_u$ denote the number of sampled unknown positions along ray $r$. When the ground-truth first surface intersection lies at the zero-indexed $j$-th unknown sample, we encode the target as
\begin{equation}
    (b_r,y_r)=\left(1,\;2\frac{j+0.5}{n_u}-1\right),
    \label{eq:unknown_arc_encoding}
\end{equation}
where $b_r\in\{-1,1\}$ indicates whether a new surface intersection occurs in unobserved space and $y_r\in[-1,1]$ specifies its normalized position within the unknown sample sequence. Supervised rays without a new intersection in unobserved space are assigned $(b_r,y_r)=(-1,1)$, and rays lacking valid supervision are masked out during training. This parameterization focuses the capacity of the generative model entirely on unseen 3D geometry while preserving exact consistency with the partial map.

\smallskip
\noindent\textbf{Conditional Rectified-Flow Generation.}
We model the two-channel unobserved-surface representation using a conditional rectified-flow network~\cite{liu2022flow,lipman2022flow}. Given intermediate flow state $\mathbf{x}_\tau$, flow time $\tau\in[0,1]$, and the frustum conditioning map $C_c$, a 2D U-Net with a self-attention bottleneck predicts the velocity field
\begin{equation}
    v_\theta=F_\theta([\mathbf{x}_\tau;C_c],\tau),
    \label{eq:flow_velocity_prediction}
\end{equation}
where $[\cdot;\cdot]$ denotes channel-wise concatenation. At inference, we integrate the learned velocity field from $K$ Gaussian noise initializations via Euler steps to obtain $K$ predicted pairs $(\hat b,\hat y)$. Each predicted intersection $(\hat b_r > 0)$ is mapped back to its corresponding 3D distance along the unknown samples of ray $r$, whereas rays without a predicted new hit retain their known-surface depth or no-hit status from $P_t$. This yields $K$ map-consistent first-surface depth predictions $\{\hat D_t^{(k)}(c)\}_{k=1}^{K}$ for candidate pose $c$. Because occluded regions can support distinct 3D structures (such as a nearby wall, a recessed facade, or open space), drawing $K$ predictions captures plausible geometric variations for expected coverage estimation without reconstructing a full 3D scene. At each planning step, we reuse the same $K$ initial noise draws across candidate poses, enabling sample-index pairing during joint-coverage evaluation.

\begin{table*}[t]
    \caption{\textbf{Quantitative comparison on indoor and outdoor active 3D mapping benchmarks.} Results are reported on six unseen Macarons++ scenes and 12 MP3D validation floors. We report AUC and surface coverage (Cov), with higher values indicating better performance. Bold and underlined values denote the best and second-best results, respectively. $\dagger$ indicates baseline results adapted to the shared evaluation protocol.}
    \label{tab:main}
    \centering
    \small
    \setlength{\tabcolsep}{3pt}
    \resizebox{\textwidth}{!}{%
    \begin{tabular}{@{}lcccccccccccc@{}}
        \toprule
        & \multicolumn{6}{c}{\textbf{Outdoor (unseen) $\cdot$ 100 steps}}
        & \multicolumn{6}{c}{\textbf{Indoor (unseen) $\cdot$ 150 steps}} \\
        \cmidrule(lr){2-7} \cmidrule(l){8-13}
        Method & AUC@20 & AUC@50 & AUC@100 & Cov@20 & Cov@50 & Final@100
               & AUC@20 & AUC@50 & AUC@150 & Cov@20 & Cov@50 & Final@150 \\
        \midrule

        Random Walk$^\dagger$
        & 0.157 & 0.279 & 0.391 & 0.252 & 0.430 & 0.562
        & 0.079 & 0.119 & 0.204 & 0.118 & 0.177 & 0.294 \\

        SCONE~\cite{guedon2022scone}
        & 0.318 & 0.458 & 0.546 & 0.479 & 0.597 & 0.647
        & \underline{0.131} & \underline{0.201} & \underline{0.302} & \underline{0.197} & 0.281 & \underline{0.410} \\

        MACARONS$^\dagger$~\cite{guedon2023macarons}
        & \underline{0.331} & 0.495 & 0.604 & 0.489 & 0.669 & 0.752
        & \textcolor{gray}{--} & \textcolor{gray}{--} & \textcolor{gray}{--} & \textcolor{gray}{--} & \textcolor{gray}{--} & \textcolor{gray}{--} \\

        FisherRF (Full)~\cite{jiang2024fisherrf}
        & 0.158 & 0.274 & 0.402 & 0.246 & 0.446 & 0.591
        & 0.074 & 0.132 & 0.237 & 0.120 & 0.211 & 0.353 \\

        MAGICIAN~\cite{li2026magician}
        & 0.300 & \underline{0.516} & \underline{0.686} & \underline{0.518} & \underline{0.758} & \underline{0.901}
        & 0.117 & 0.194 & 0.289 & 0.184 & \underline{0.287} & 0.363 \\

        \midrule
        \textbf{Seen2Map\textsuperscript{Ours}}
        & \textbf{0.432} & \textbf{0.652} & \textbf{0.783} & \textbf{0.676} & \textbf{0.872} & \textbf{0.930}
        & \textbf{0.137} & \textbf{0.227} & \textbf{0.396} & \textbf{0.213} & \textbf{0.342} & \textbf{0.568} \\

        \bottomrule
    \end{tabular}%
    }
\end{table*}

\subsection{Joint-Coverage Generative Replanning}
\label{sec:coverage_aware_planning}

\noindent\textbf{Predicted 3D Novel-Surface Coverage.}
For each candidate pose $c$ and generated prediction $\hat D_t^{(k)}(c)$, we back-project valid surface intersections into 3D space. A predicted 3D point is considered novel if it lies within the mapping domain and is farther than $\epsilon_{\mathrm{cov}}$ from observed surfaces in $P_t$. We discretize novel points into 3D coverage cells and assign each point a depth-dependent surface-area weight $w(z)=\min\{(z/z_0)^2,1\}$, where $z$ is its observation depth and $z_0$ is a reference scale. Retaining the maximum weight within each cell yields the predicted novel-coverage set $\mathcal{S}_t^{(k)}(c)$.

\smallskip
\noindent\textbf{Multi-View Joint Coverage and Replanning.}
Myopic single-view selection ignores overlapping surface coverage across consecutive actions. To encourage complementary observations across successive moves while keeping candidate evaluation lightweight, we instantiate joint-coverage evaluation over two-step candidate sequences $(c_1, c_2)$, where $c_1\in\mathcal{C}_t$ and $c_2\in\mathcal{N}_t(c_1)$ denotes a reachable next viewpoint from $c_1$. For each prediction index $k$, we compute the weighted spatial union of newly covered 3D cells across the sequence and average the resulting joint gains over the $K$ predictions:
\begin{equation}
    c_t^* = \operatorname*{arg\,max}_{c_1\in\mathcal{C}_t}\,\max_{c_2\in\mathcal{N}_t(c_1)}\!
    \frac{1}{K}\!\sum_{k=1}^{K}
    \big|\mathcal{S}_t^{(k)}(c_1)\!\cup\!\mathcal{S}_t^{(k)}(c_2)\big|_w,
    \label{eq:next_best_view_selection}
\end{equation}
where $\mathcal{Q}_t$ denotes the set of 3D coverage cells in the mapping domain, and $|\cdot|_w$ sums their weights, taking the maximum weight for cells covered by both views so overlapping surfaces are counted only once:
\begin{equation}
    \big|\mathcal{S}_t^{(k)}\!(c_1)\!\cup\!\mathcal{S}_t^{(k)}\!(c_2)\big|_w
    \!=\! \sum_{q\in\mathcal{Q}_t}\!\max\{w_q^{(k)}\!(c_1),w_q^{(k)}\!(c_2)\},
    \label{eq:weighted_coverage_union}
\end{equation}
with $w_q^{(k)}(c)$ denoting the weight of cell $q$ for view $c$ under prediction $k$ (zero if uncovered). If $\mathcal{N}_t(c_1)=\emptyset$, the score reduces to the single-view gain of $c_1$.

Computing the spatial union independently for each prediction $k$ before averaging preserves distinct possible surface locations, rather than averaging depth maps into geometrically inconsistent surfaces. We pair predictions with the same noise index across candidate viewpoints to evaluate their joint coverage. During lookahead, generated surfaces are never fused into $P_t$; the agent executes only the first viewpoint $c_t^*$, integrates the newly acquired real depth measurement to form $P_{t+1}$, and replans in closed loop.

\subsection{Training Objectives}
\label{sec:training_objectives}

We jointly train the 3D VAE and the conditional rectified-flow network with an objective combining flow matching, partial-map reconstruction, and latent regularization:
\begin{equation}
    \mathcal{L}=\mathcal{L}_{\mathrm{FM}}
    +\lambda_{\mathrm{rec}}\mathcal{L}_{\mathrm{rec}}
    +\beta(s)\mathcal{L}_{\mathrm{KL}},
    \label{eq:total_training_loss}
\end{equation}
where $\lambda_{\mathrm{rec}}$ balances geometric reconstruction and $\beta(s)$ anneals KL regularization over training step $s$.

\smallskip
\noindent\textbf{Flow Matching.}
Given ground-truth unobserved-interval target $\mathbf{x}_1$, we sample $\epsilon\sim\mathcal{N}(0,I)$ and $\tau\sim\mathcal{U}(0,1)$ to form the linear interpolant $\mathbf{x}_\tau=(1-\tau)\epsilon+\tau\mathbf{x}_1$, training the flow network to predict the target velocity $\mathbf{x}_1-\epsilon$. With $m_r\in\{0,1\}$ indicating whether ray $r$ carries valid unknown-region supervision, the flow-matching loss is
\begin{equation}
    \mathcal{L}_{\mathrm{FM}} =
    \frac{
        \sum_r m_r
        \left\|
        F_\theta([\mathbf{x}_\tau;C_c],\tau)_r
        -(\mathbf{x}_{1,r}-\epsilon_r)
        \right\|_2^2
    }{
        2\sum_r m_r
    }.
    \label{eq:flow_matching_loss}
\end{equation}
\noindent\textbf{Geometry Reconstruction and Latent Regularization.}
During training, the 3D VAE decoder reconstructs the partial TSDF input using class-balanced cross-entropy over observed-surface, free-space, and unknown states together with an SDF error on observed surface blocks, yielding $\mathcal{L}_{\mathrm{rec}}=\mathcal{L}_{\mathrm{CE}}+\mathcal{L}_{\mathrm{SDF}}$. Valid latent blocks are regularized via $\mathcal{L}_{\mathrm{KL}}=D_{\mathrm{KL}}\big(q_\phi(z\mid X_t,M_t)\,\|\,\mathcal{N}(0,I)\big)$. While the 3D decoder receives reparameterized latent samples during training, frustum projection conditions on the deterministic latent mean $\mu_t$.

\endgroup
\section{Experiments}
\label{sec:experiments}

\begin{figure*}[t]
    \centering
    \includegraphics[width=\textwidth]{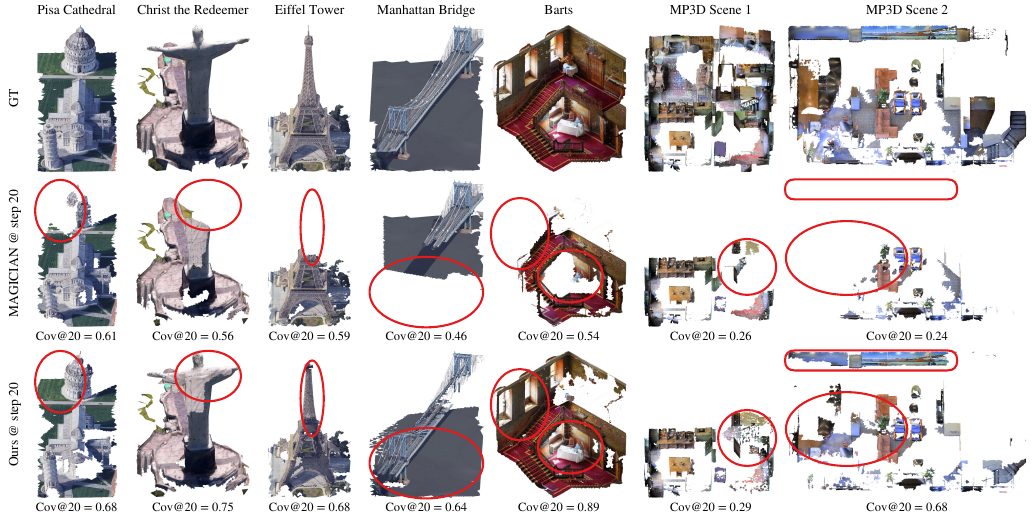}
    \caption{\textbf{Early-stage observed surface coverage.} The top row shows complete ground-truth textured meshes, while the middle and bottom rows show the corresponding surface regions observed by MAGICIAN and Seen2Map, respectively, after 20 exploration steps. Both methods share the same initial viewpoint and visualization camera for each scene. Red ellipses highlight representative differences in observed surface extent, illustrating the additional regions covered by Seen2Map. Cov@20 denotes surface coverage at step 20 under the corresponding benchmark protocol. Results show our method achieves more complete coverage across multiple indoor and outdoor scenes.}
    \label{fig:early_stage_coverage}
\end{figure*}

\subsection{Experimental Setup}
\label{sec:experimental_setup}

\noindent\textbf{Datasets and Evaluation Protocol.}
We train Seen2Map on the Matterport3D (MP3D) training split~\cite{chang2017matterport3d} and six training scenes from Macarons++. Outdoor evaluation covers six held-out Macarons++ scenes unseen during training by both Seen2Map and the MACARONS occupancy model used in MAGICIAN~\cite{li2026magician}, with 100 exploration steps from five shared starting viewpoints per scene. Indoor evaluation covers 12 MP3D validation floors across five houses, with 150 steps from two shared starting viewpoints per floor. Coverage and AUC are averaged over starting viewpoints, then equally weighted across scenes or floors.

\noindent\textbf{Evaluation Metrics.}
We evaluate exploration efficiency using surface coverage (Cov) and normalized area under the coverage curve (AUC). Cov@$T$ measures coverage at step $T$, while AUC@$T$ is the trapezoidal integral of coverage from step 0 to $T$, normalized by $T$. Both metrics are reported at steps 20, 50, and the final horizon under the respective benchmark coverage protocols.

\noindent\textbf{Implementation Details.}
Seen2Map uses a 3D VAE encoder and a Frustum Aggregator to project latent geometry along candidate camera rays. We use a $64\times114$ ray grid with 32 samples per ray. The 76-channel conditioning map combines a 64-channel projected 3D prior, 11-channel TSDF visibility cues, and a ray-validity mask. We train for 40,000 iterations on four NVIDIA L40S GPUs. At inference, the shared latent representation is refreshed every 10 exploration steps, and $K=4$ first-surface depth predictions are generated using 10 Euler steps. Outdoor viewpoints are selected through two-step Joint-Coverage Generative Replanning. Runtime comparisons with MAGICIAN use dedicated NVIDIA L40S GPUs under fixed inference and search configurations.

\begin{figure}[!t]
    \centering
    \includegraphics[width=0.95\columnwidth]{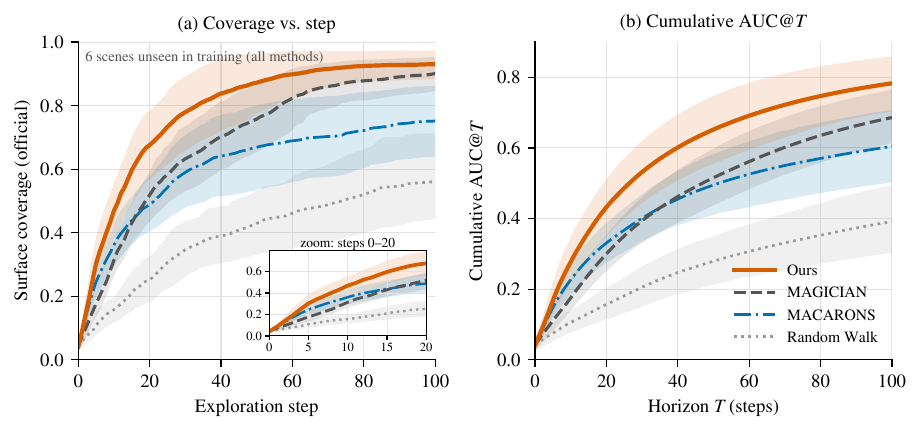}
    \caption{\textbf{Exploration efficiency on six unseen Macarons++ scenes.} (a) Surface coverage over 100 steps, with an inset highlighting steps 0--20. (b) Cumulative AUC@T as a function of the exploration horizon $T$. Results are averaged with equal scene weight over six scenes unseen during training, each evaluated from five starting viewpoints. Shading indicates 95\% CIs.}
    \label{fig:fig3_exploration_efficiency}
\end{figure}

\begin{figure*}[t]
    \centering
    \includegraphics[width=\textwidth]{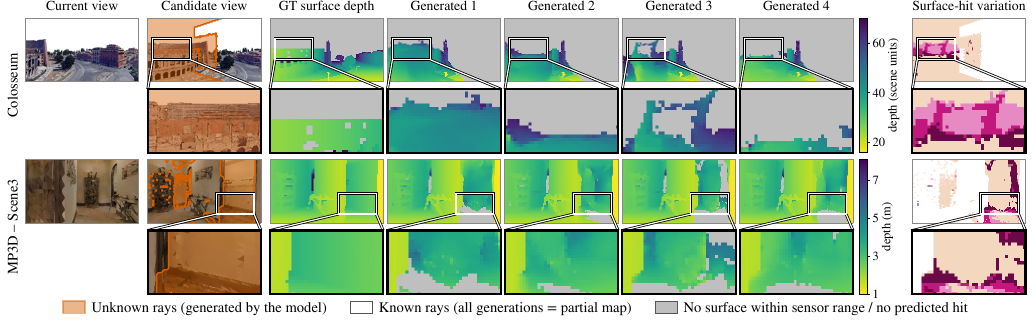}
    \caption{\textbf{Generative unseen-surface predictions during online exploration.}
    During candidate-view evaluation, before selecting the next viewpoint, Seen2Map generates four first-surface depth predictions conditioned on the current partial map. Each row shows the current and candidate RGB views, ground-truth surface depth, four generated predictions, and their surface-hit variation. Zoomed-in regions highlight local differences in predicted surface depth and hit status. Orange overlays indicate rays traversing unknown regions, while known rays remain constrained by existing observations. The surface-hit variation map highlights disagreements in valid surface hits across generated samples rather than the full variance of predicted depths. RGB views and ground-truth depth are shown only for visualization.}
    \label{fig:multi_hypothesis_depth}
\end{figure*}

\subsection{Comparison with Existing Methods}
\label{sec:comparison}

We compare Seen2Map against Random Walk, SCONE~\cite{guedon2022scone}, MACARONS~\cite{guedon2023macarons}, FisherRF~\cite{jiang2024fisherrf}, and MAGICIAN~\cite{li2026magician}. As shown in \cref{tab:main}, Seen2Map outperforms all baselines across every reported metric on both benchmarks. On Macarons++, its advantage over MAGICIAN is most pronounced during early exploration, while the gap in final coverage remains relatively small. As illustrated in \cref{fig:fig3_exploration_efficiency}, this lead emerges rapidly and gradually narrows during later exploration, indicating more efficient acquisition of previously unobserved surfaces. This behavior is consistent with Seen2Map's joint-coverage planning objective, which favors complementary future observations. On MP3D, by contrast, the advantage over SCONE becomes more pronounced over longer exploration horizons, reflecting sustained gains in surface coverage. \Cref{fig:early_stage_coverage} illustrates the spatial differences in observed surface coverage after 20 exploration steps. Starting from matched viewpoints, Seen2Map observes additional surface regions that remain unobserved by MAGICIAN under the same exploration budget.

We further investigate online planning and exploration efficiency in \cref{tab:planning_efficiency}. Despite generating multiple future-depth predictions, Seen2Map evaluates substantially fewer candidate viewpoints and achieves lower per-step planning and cycle times than MAGICIAN. More importantly, Seen2Map reaches 80\% surface coverage 2.4$\times$ faster, exceeding the 1.6$\times$ reduction in per-step cycle time. This difference reflects the combined benefits of efficient online planning and faster coverage acquisition, allowing Seen2Map to reach the same coverage target with substantially less exploration time.

\begin{table}[t]
    \caption{\textbf{Online planning and exploration efficiency on Macarons++.} Results are evaluated on six unseen scenes. Plan and Cycle denote per-step planning and total cycle times, respectively. Views reports the number of evaluated candidate viewpoints per step, while Time@80\% measures the time required to reach 80\% surface coverage. Parentheses indicate relative speedups for timing metrics and the reduction factor for evaluated views compared with MAGICIAN.}
    \label{tab:planning_efficiency}
    \centering
    \small
    \setlength{\tabcolsep}{3pt}
    \renewcommand{\arraystretch}{1.1}
    \resizebox{\columnwidth}{!}{%
    \begin{tabular}{@{}lcccc@{}}
        \toprule
        Method
        & \mbox{Plan (s) $\downarrow$}
        & \mbox{Cycle (s) $\downarrow$}
        & \mbox{Views $\downarrow$}
        & \mbox{Time@80\% (s) $\downarrow$} \\
        \midrule
        MAGICIAN
        & 5.64 & 5.95 & 599 & 283 \\
        \textbf{Seen2Map\textsuperscript{Ours}}
        & \textbf{3.37 (1.7$\times$)}
        & \textbf{3.73 (1.6$\times$)}
        & \textbf{38 (16$\times$)}
        & \textbf{119 (2.4$\times$)} \\
        \bottomrule
    \end{tabular}%
    }
\end{table}

\subsection{Ablation Studies}
\label{sec:ablation_studies}

To investigate the utility of generative future-depth prediction, we compare deterministic regression, single-sample generation, and alternative prediction aggregation strategies in \cref{tab:prediction_ablation}. Unlike pointwise depth metrics that evaluate isolated estimates, the Energy Score (lower is better) assesses the full predictive distribution of generated first-surface depth maps by jointly accounting for fidelity to the ground-truth observation and inter-sample spread. Although the deterministic U-Net produces a direct depth estimate, it yields the lowest final coverage, whereas evaluating only a single generated sample results in the highest Energy Score. Averaging multiple samples improves estimation accuracy over single-sample generation, yet collapses distinct future geometric possibilities into a single deterministic estimate. In contrast, Seen2Map retains multiple discrete predictions, attaining both the lowest Energy Score and the highest final surface coverage. These findings confirm that capturing the predictive distribution of future observations retains richer structural information than single-estimate baselines, thereby enhancing coverage-based planning.

\Cref{fig:multi_hypothesis_depth} further illustrates the diversity of generated future observations. For the same candidate viewpoint, the generated depth maps exhibit variations in first-surface depth and surface-hit status across unknown regions, while preserving geometric constraints from the observed map. These differences reflect alternative possible surface configurations that can affect the estimated coverage of candidate viewpoints.

We further examine how the planning strategy utilizes generated future observations in \cref{tab:ablation_hypothesis_planning}. Two-step Joint-Coverage Generative Replanning consistently improves both AUC and final coverage over greedy one-step planning across all tested sample counts under the same exploration budget. Notably, even planning with a single generated sample outperforms one-step planning with eight samples. Meanwhile, increasing the sample count does not yield monotonic gains. These findings demonstrate that reasoning over complementary surface coverage across consecutive viewpoints without double-counting overlapping regions is far more effective than simply increasing the number of generated predictions.

Finally, we investigate the contribution of VAE-derived geometric features to future-depth prediction in \cref{tab:conditioning_ablation}. Starting from a baseline conditioned solely on explicit TSDF visibility cues, incorporating the projected 3D prior improves surface-hit prediction accuracy, raising Hit F1 from 68.6\% to 72.0\%. This upstream geometric improvement directly translates into higher early-stage AUC and final surface coverage, indicating that the projected 3D prior provides complementary structural context beyond explicit TSDF visibility cues. These results confirm the effectiveness of Frustum-Guided 3D Prior Projection in conditioning future observation predictions and improving overall active mapping performance.

\begin{table}[t]
    \caption{\textbf{Ablation of future-depth prediction and aggregation strategies.}
    We evaluate prediction quality and closed-loop coverage on six unseen Macarons++ scenes.
    Energy Score measures the quality of the predicted distribution of first-surface depth maps, with lower values indicating better predictions.
    Cov@100 denotes surface coverage after 100 exploration steps.
    Bold indicates the best results.}
    \label{tab:prediction_ablation}
    \centering
    \small
    \setlength{\tabcolsep}{5pt}
    \renewcommand{\arraystretch}{1.2}
    \begin{tabular}{@{}lcc@{}}
        \toprule
        Prediction Strategy
        & Energy Score $\downarrow$
        & Cov@100 $\uparrow$ \\
        \midrule
        Det. U-Net & 7.15 & 0.915 \\
        Single Sample & 8.57 & 0.919 \\
        Mean $(b,y)$ & 7.47 & 0.922 \\
        Mean Depth & 7.25 & 0.921 \\
        \midrule
        \textbf{Seen2Map\textsuperscript{Ours}}
        & \textbf{4.93} & \textbf{0.930} \\
        \bottomrule
    \end{tabular}
\end{table}

\begin{table}[t]
    \caption{\textbf{Ablation of sample count and planning strategy on Macarons++.}
    We compare one-step coverage planning with two-step Joint-Coverage Generative Replanning on six unseen scenes, using the same frozen model and candidate viewpoints.
    \textbf{Final} denotes surface coverage after 100 exploration steps.
    Shaded cells indicate the default configuration ($K=4$), and bold values indicate the best results.}
    \label{tab:ablation_hypothesis_planning}
    \centering
    \small
    \setlength{\tabcolsep}{2pt}
    \renewcommand{\arraystretch}{1.1}
    \resizebox{\columnwidth}{!}{%
    \begin{tabular}{@{}ccccccc@{}}
        \toprule
        & \multicolumn{3}{c}{One-Step Coverage}
        & \multicolumn{3}{c}{Joint-Coverage Replanning} \\
        \cmidrule(lr){2-4} \cmidrule(l){5-7}
        $K$
        & AUC@20 & AUC@100 & Final
        & AUC@20 & AUC@100 & Final \\
        \midrule
        1 & 0.388 & 0.748 & 0.900
          & 0.423 & 0.778 & 0.919 \\
        2 & 0.395 & 0.757 & 0.909
          & 0.431 & 0.782 & 0.926 \\
        4 & 0.401 & 0.756 & 0.901
          & \cellcolor{gray!20}\textbf{0.432}
          & \cellcolor{gray!20}\textbf{0.783}
          & \cellcolor{gray!20}\textbf{0.930} \\
        8 & 0.404 & 0.759 & 0.911
          & 0.425 & 0.781 & 0.916 \\
        \bottomrule
    \end{tabular}%
    }
\end{table}

\begin{table}[t]
    \caption{\textbf{Ablation of geometric conditioning in Seen2Map.}
    We evaluate TSDF visibility cues and the projected 3D prior on six unseen Macarons++ scenes.
    Hit F1 measures surface-hit prediction quality, while AUC@20 and Final evaluate exploration performance.
    Final denotes surface coverage after 100 steps.
    Bold indicates the best results.}
    \label{tab:conditioning_ablation}
    \centering
    \normalsize
    \setlength{\tabcolsep}{4pt}
    \renewcommand{\arraystretch}{1.2}
    \begin{tabular}{@{}ccccc@{}}
        \toprule
        \shortstack{TSDF\\Cues}
        & \shortstack{3D\\Prior}
        & Hit F1 (\%) $\uparrow$
        & AUC@20 $\uparrow$
        & Final $\uparrow$ \\
        \midrule
        -- & $\checkmark$
        & 51.5 & 0.408 & 0.907 \\
        $\checkmark$ & --
        & 68.6 & 0.430 & 0.913 \\
        $\checkmark$ & $\checkmark$
        & \textbf{72.0}
        & \textbf{0.440}
        & \textbf{0.927} \\
        \bottomrule
    \end{tabular}
\end{table}

\section{Conclusion}
\label{sec:conclusion}

We presented \textbf{Seen2Map}, an active 3D mapping framework that leverages generative 3D scene priors to improve both exploration performance and online planning speed. Rather than decoding dense 3D volumes or relying on exhaustive trajectory search, Seen2Map periodically encodes the partial TSDF map into a shared 3D latent representation and projects these features along candidate viewing frustums to generate only the visible surfaces relevant to coverage evaluation. Conditioned on current map visibility, our rectified-flow model preserves verified free space and known surfaces while predicting sharp 3D structures within unobserved regions. Evaluating the spatial union of predicted novel-surface coverage across consecutive viewpoints and averaging scores over $K$ predictions allows the planner to select complementary moves over a small candidate set, achieving large gains in early exploration, higher final coverage, and faster online planning across unseen indoor and outdoor scenes. Looking ahead, while Seen2Map currently selects among discrete viewpoints in static scenes with known camera poses, extending our frustum-guided generative prior to continuous trajectory optimization under real-world localization and sensor noise, as well as semantic and task-driven exploration in dynamic environments, offers promising directions for future work.
\pagebreak
\section*{LLM Usage Statement}

GPT-6.1 and Opus 5.5 were used strictly to assist with drafting and language editing. Every AI-assisted passage was manually revised by the authors, with all technical claims strictly verified against our source code and evaluation logs. No references were generated or retrieved using AI. The authors take full responsibility for all content, claims, and artifacts in this paper.
{
    \small
    \bibliographystyle{ieeenat_fullname}
    \bibliography{main}

\begin{thebibliography}{52}
\providecommand{\natexlab}[1]{#1}
\providecommand{\url}[1]{\texttt{#1}}
\expandafter\ifx\csname urlstyle\endcsname\relax
  \providecommand{\doi}[1]{doi: #1}\else
  \providecommand{\doi}{doi: \begingroup \urlstyle{rm}\Url}\fi

\bibitem[Bircher et~al.(2016)Bircher, Kamel, Alexis, Oleynikova, and Siegwart]{bircher2016receding}
Andreas Bircher, Mina Kamel, Kostas Alexis, Helen Oleynikova, and Roland Siegwart.
\newblock Receding horizon" next-best-view" planner for 3d exploration.
\newblock In \emph{2016 IEEE international conference on robotics and automation (ICRA)}, pages 1462--1468. IEEE, 2016.

\bibitem[Bokhovkin et~al.(2025)Bokhovkin, Meng, Tulsiani, and Dai]{bokhovkin2025scenefactor}
Aleksey Bokhovkin, Quan Meng, Shubham Tulsiani, and Angela Dai.
\newblock Scenefactor: Factored latent 3d diffusion for controllable 3d scene generation.
\newblock In \emph{Proceedings of the IEEE/CVF Conference on Computer Vision and Pattern Recognition}, pages 628--639, 2025.

\bibitem[Cao et~al.(2021)Cao, Zhu, Choset, and Zhang]{cao2021tare}
Chao Cao, Hongbiao Zhu, Howie Choset, and Ji Zhang.
\newblock Tare: A hierarchical framework for efficiently exploring complex 3d environments.
\newblock In \emph{Robotics: Science and systems}, page~2, 2021.

\bibitem[Cao et~al.(2025)Cao, Yu, Liu, Wang, Xue, and Fu]{cao2025mvgenmaster}
Chenjie Cao, Chaohui Yu, Shang Liu, Fan Wang, Xiangyang Xue, and Yanwei Fu.
\newblock Mvgenmaster: Scaling multi-view generation from any image via 3d priors enhanced diffusion model.
\newblock In \emph{2025 IEEE/CVF Conference on Computer Vision and Pattern Recognition (CVPR)}, pages 6045--6056. IEEE, 2025.

\bibitem[Chang et~al.(2017)Chang, Dai, Funkhouser, Halber, Niebner, Savva, Song, Zeng, and Zhang]{chang2017matterport3d}
Angel~X. Chang, Angela Dai, Thomas~A. Funkhouser, Maciej Halber, Matthias Niebner, Manolis Savva, Shu-Ran Song, Andy Zeng, and Yin-Da Zhang.
\newblock Matterport3d: Learning from rgb-d data in indoor environments.
\newblock \emph{2017 International Conference on 3D Vision (3DV)}, pages 667--676, 2017.

\bibitem[Chen et~al.(2025{\natexlab{a}})Chen, Zhan, Chen, Xu, Yan, Cai, and Xu]{chen2025activegamer}
Liyan Chen, Huangying Zhan, Kevin Chen, Xiangyu Xu, Qingan Yan, Changjiang Cai, and Yi Xu.
\newblock Activegamer: Active gaussian mapping through efficient rendering.
\newblock In \emph{2025 IEEE/CVF Conference on Computer Vision and Pattern Recognition (CVPR)}, pages 16486--16497. IEEE, 2025{\natexlab{a}}.

\bibitem[Chen et~al.(2026)Chen, Dai, Adang, Gao, and Schwager]{chen2026coverage}
Timothy Chen, Adam Dai, Maximilian Adang, Grace Gao, and Mac Schwager.
\newblock Coverage optimization for camera view selection.
\newblock \emph{arXiv preprint arXiv:2604.05259}, 2026.

\bibitem[Chen et~al.(2025{\natexlab{b}})Chen, Bi, Huang, Zheng, and Duan]{chen2025scenecompleter}
Weiliang Chen, Jiayi Bi, Yuanhui Huang, Wenzhao Zheng, and Yueqi Duan.
\newblock Scenecompleter: Dense 3d scene completion for generative novel view synthesis.
\newblock \emph{arXiv preprint arXiv:2506.10981}, 2025{\natexlab{b}}.

\bibitem[Chen et~al.(2024)Chen, Li, Wang, Xue, and Pang]{chen2024gennbv}
Xiao Chen, Quanyi Li, Tai Wang, Tianfan Xue, and Jiangmiao Pang.
\newblock Gennbv: Generalizable next-best-view policy for active 3d reconstruction.
\newblock In \emph{2024 IEEE/CVF Conference on Computer Vision and Pattern Recognition (CVPR)}, pages 16436--16445. IEEE, 2024.

\bibitem[Chen et~al.(2025{\natexlab{c}})Chen, Wang, Li, Huang, Pang, and Xue]{chen2025gleam}
Xiao Chen, Tai Wang, Quanyi Li, Tao Huang, Jiangmiao Pang, and Tianfan Xue.
\newblock Gleam: Learning generalizable exploration policy for active mapping in complex 3d indoor scenes.
\newblock In \emph{2025 IEEE/CVF International Conference on Computer Vision (ICCV)}, pages 5558--5568. IEEE, 2025{\natexlab{c}}.

\bibitem[Cheng et~al.(2023)Cheng, Lee, Tulyakov, Schwing, and Gui]{cheng2023sdfusion}
Yen-Chi Cheng, Hsin-Ying Lee, Sergey Tulyakov, Alexander~G Schwing, and Liang-Yan Gui.
\newblock Sdfusion: Multimodal 3d shape completion, reconstruction, and generation.
\newblock In \emph{Proceedings of the IEEE/CVF conference on computer vision and pattern recognition}, pages 4456--4465, 2023.

\bibitem[Feng et~al.(2024)Feng, Zhan, Chen, Yan, Xu, Cai, Li, Zhu, and Xu]{feng2024naruto}
Ziyue Feng, Huangying Zhan, Zheng Chen, Qingan Yan, Xiangyu Xu, Changjiang Cai, Bing Li, Qilun Zhu, and Yi Xu.
\newblock Naruto: Neural active reconstruction from uncertain target observations.
\newblock In \emph{2024 IEEE/CVF Conference on Computer Vision and Pattern Recognition (CVPR)}, pages 21572--21583. IEEE, 2024.

\bibitem[Gu{\'e}don et~al.(2022)Gu{\'e}don, Monasse, and Lepetit]{guedon2022scone}
Antoine Gu{\'e}don, Pascal Monasse, and Vincent Lepetit.
\newblock Scone: Surface coverage optimization in unknown environments by volumetric integration.
\newblock \emph{Advances in Neural Information Processing Systems}, 35:\penalty0 20731--20743, 2022.

\bibitem[Gu{\'e}don et~al.(2023)Gu{\'e}don, Monnier, Monasse, and Lepetit]{guedon2023macarons}
Antoine Gu{\'e}don, Tom Monnier, Pascal Monasse, and Vincent Lepetit.
\newblock Macarons: Mapping and coverage anticipation with rgb online self-supervision.
\newblock In \emph{2023 IEEE/CVF Conference on Computer Vision and Pattern Recognition (CVPR)}, pages 940--951. IEEE, 2023.

\bibitem[Guizilini et~al.(2025)Guizilini, Irshad, Chen, Shakhnarovich, and Ambrus]{guizilini2025zero}
Vitor Guizilini, Muhammad~Zubair Irshad, Dian Chen, Greg Shakhnarovich, and Rares Ambrus.
\newblock Zero-shot novel view and depth synthesis with multi-view geometric diffusion.
\newblock In \emph{2025 IEEE/CVF Conference on Computer Vision and Pattern Recognition (CVPR)}, pages 764--776. IEEE, 2025.

\bibitem[Jiang et~al.(2024)Jiang, Lei, and Daniilidis]{jiang2024fisherrf}
Wen Jiang, Boshu Lei, and Kostas Daniilidis.
\newblock Fisherrf: Active view selection and mapping with radiance fields using fisher information.
\newblock In \emph{European conference on computer vision}, pages 422--440. Springer, 2024.

\bibitem[Jiang et~al.(2025)Jiang, Lei, Ashton, and Daniilidis]{jiang2025multimodal}
Wen Jiang, Boshu Lei, Katrina Ashton, and Kostas Daniilidis.
\newblock Multimodal llm guided exploration and active mapping using fisher information.
\newblock In \emph{2025 IEEE/CVF International Conference on Computer Vision (ICCV)}, pages 5392--5404. IEEE, 2025.

\bibitem[Jin et~al.(2024)Jin, Gao, Wang, Wu, Lu, Xu, and Gao]{jin2024gs}
Rui Jin, Yuman Gao, Yingjian Wang, Yuze Wu, Haojian Lu, Chao Xu, and Fei Gao.
\newblock Gs-planner: A gaussian-splatting-based planning framework for active high-fidelity reconstruction.
\newblock In \emph{2024 IEEE/RSJ International Conference on Intelligent Robots and Systems (IROS)}, pages 11202--11209. IEEE, 2024.

\bibitem[Kerbl et~al.(2023)Kerbl, Kopanas, Leimk{\"u}hler, Drettakis, et~al.]{kerbl20233d}
Bernhard Kerbl, Georgios Kopanas, Thomas Leimk{\"u}hler, George Drettakis, et~al.
\newblock 3d gaussian splatting for real-time radiance field rendering.
\newblock \emph{ACM Trans. Graph.}, 42\penalty0 (4):\penalty0 139--1, 2023.

\bibitem[Kingma and Welling(2013)]{kingma2013auto}
Diederik~P Kingma and Max Welling.
\newblock Auto-encoding variational bayes.
\newblock \emph{arXiv preprint arXiv:1312.6114}, 2013.

\bibitem[Li et~al.(2025{\natexlab{a}})Li, Zhang, Li, Xu, Hu, Li, Cheng, Gu, Xue, and Shan]{li2025nvcomposer}
Lingen Li, Zhaoyang Zhang, Yaowei Li, Jiale Xu, Wenbo Hu, Xiaoyu Li, Weihao Cheng, Jinwei Gu, Tianfan Xue, and Ying Shan.
\newblock Nvcomposer: Boosting generative novel view synthesis with multiple sparse and unposed images.
\newblock In \emph{2025 IEEE/CVF Conference on Computer Vision and Pattern Recognition (CVPR)}, pages 777--787. IEEE, 2025{\natexlab{a}}.

\bibitem[Li et~al.(2025{\natexlab{b}})Li, Gu{\'e}don, Boittiaux, Chen, and Lepetit]{li2025nextbestpath}
Shiyao Li, Antoine Gu{\'e}don, Cl{\'e}mentin Boittiaux, Shizhe Chen, and Vincent Lepetit.
\newblock Nextbestpath: Efficient 3d mapping of unseen environments.
\newblock In \emph{International Conference on Learning Representations}, pages 49464--49482, 2025{\natexlab{b}}.

\bibitem[Li et~al.(2026{\natexlab{a}})Li, Gu{\'e}don, Chen, and Lepetit]{li2026magician}
Shiyao Li, Antoine Gu{\'e}don, Shizhe Chen, and Vincent Lepetit.
\newblock Magician: Efficient long-term planning with imagined gaussians for active mapping.
\newblock In \emph{Proceedings of the IEEE/CVF Conference on Computer Vision and Pattern Recognition}, pages 21606--21615, 2026{\natexlab{a}}.

\bibitem[Li et~al.(2023)Li, Yu, Choy, Xiao, Alvarez, Fidler, Feng, and Anandkumar]{li2023voxformer}
Yiming Li, Zhiding Yu, Christopher Choy, Chaowei Xiao, Jose~M Alvarez, Sanja Fidler, Chen Feng, and Anima Anandkumar.
\newblock Voxformer: Sparse voxel transformer for camera-based 3d semantic scene completion.
\newblock In \emph{2023 IEEE/CVF Conference on Computer Vision and Pattern Recognition (CVPR)}, pages 9087--9098. IEEE, 2023.

\bibitem[Li et~al.(2025{\natexlab{c}})Li, Kuang, Li, Hao, Yan, Zhou, and Zhang]{li2025activesplat}
Yuetao Li, Zijia Kuang, Ting Li, Qun Hao, Zike Yan, Guyue Zhou, and Shaohui Zhang.
\newblock Activesplat: High-fidelity scene reconstruction through active gaussian splatting.
\newblock \emph{IEEE Robotics and Automation Letters}, 10\penalty0 (8):\penalty0 8099--8106, 2025{\natexlab{c}}.

\bibitem[Li et~al.(2026{\natexlab{b}})Li, Li, and Lee]{li2026active3d}
Yan Li, Yingzhao Li, and Gim~Hee Lee.
\newblock Active3d: Active high-fidelity 3d reconstruction via multi-level uncertainty quantification.
\newblock In \emph{Proceedings of the AAAI Conference on Artificial Intelligence}, pages 6557--6565, 2026{\natexlab{b}}.

\bibitem[Li et~al.(2026{\natexlab{c}})Li, Liu, and Zhao]{li2026activepolicy}
Yingzhao Li, Yanjie Liu, and Lijun Zhao.
\newblock Activepolicy: Active gaussian reconstruction and optimization strategy based on global-local information gain.
\newblock In \emph{Proceedings of the IEEE/CVF Conference on Computer Vision and Pattern Recognition}, pages 5003--5013, 2026{\natexlab{c}}.

\bibitem[Lipman et~al.(2022)Lipman, Chen, Ben-Hamu, Nickel, and Le]{lipman2022flow}
Yaron Lipman, Ricky~TQ Chen, Heli Ben-Hamu, Maximilian Nickel, and Matt Le.
\newblock Flow matching for generative modeling.
\newblock \emph{arXiv preprint arXiv:2210.02747}, 2022.

\bibitem[Liu et~al.(2022)Liu, Gong, and Liu]{liu2022flow}
Xingchao Liu, Chengyue Gong, and Qiang Liu.
\newblock Flow straight and fast: Learning to generate and transfer data with rectified flow.
\newblock \emph{arXiv preprint arXiv:2209.03003}, 2022.

\bibitem[Meng et~al.(2025)Meng, Li, Nie{\ss}ner, and Dai]{meng2025lt3sd}
Quan Meng, Lei Li, Matthias Nie{\ss}ner, and Angela Dai.
\newblock Lt3sd: Latent trees for 3d scene diffusion.
\newblock In \emph{2025 IEEE/CVF Conference on Computer Vision and Pattern Recognition (CVPR)}, pages 650--660. IEEE, 2025.

\bibitem[Meng et~al.(2026)Meng, Chen, Li, Nie{\ss}ner, and Dai]{meng2026seen2scene}
Quan Meng, Yujin Chen, Lei Li, Matthias Nie{\ss}ner, and Angela Dai.
\newblock Seen2scene: Completing realistic 3d scenes with visibility-guided flow.
\newblock In \emph{European Conference on Computer Vision}, pages 386--404. Springer, 2026.

\bibitem[Mescheder et~al.(2019)Mescheder, Oechsle, Niemeyer, Nowozin, and Geiger]{mescheder2019occupancy}
Lars Mescheder, Michael Oechsle, Michael Niemeyer, Sebastian Nowozin, and Andreas Geiger.
\newblock Occupancy networks: Learning 3d reconstruction in function space.
\newblock In \emph{2019 IEEE/CVF Conference on Computer Vision and Pattern Recognition (CVPR)}, pages 4455--4465. IEEE, 2019.

\bibitem[Mildenhall et~al.(2021)Mildenhall, Srinivasan, Tancik, Barron, Ramamoorthi, and Ng]{mildenhall2021nerf}
Ben Mildenhall, Pratul~P Srinivasan, Matthew Tancik, Jonathan~T Barron, Ravi Ramamoorthi, and Ren Ng.
\newblock Nerf: Representing scenes as neural radiance fields for view synthesis.
\newblock \emph{Communications of the ACM}, 65\penalty0 (1):\penalty0 99--106, 2021.

\bibitem[Ngo et~al.(2026)Ngo, Gan, and Kalogerakis]{ngo2026volfill}
Tuan~Duc Ngo, Chuang Gan, and Evangelos Kalogerakis.
\newblock Volfill: Single-view amodal 3d scene reconstruction with volumetric flow matching.
\newblock \emph{arXiv preprint arXiv:2605.31466}, 2026.

\bibitem[Nunes et~al.(2024)Nunes, Marcuzzi, Mersch, Behley, and Stachniss]{nunes2024scaling}
Lucas Nunes, Rodrigo Marcuzzi, Benedikt Mersch, Jens Behley, and Cyrill Stachniss.
\newblock Scaling diffusion models to real-world 3d lidar scene completion.
\newblock In \emph{2024 IEEE/CVF Conference on Computer Vision and Pattern Recognition (CVPR)}, pages 14770--14780. IEEE, 2024.

\bibitem[Pan et~al.(2022)Pan, Lai, Song, and Huang]{pan2022activenerf}
Xuran Pan, Zihang Lai, Shiji Song, and Gao Huang.
\newblock Activenerf: Learning where to see with uncertainty estimation.
\newblock In \emph{European Conference on Computer Vision}, pages 230--246. Springer, 2022.

\bibitem[Park et~al.(2019)Park, Florence, Straub, Newcombe, and Lovegrove]{park2019deepsdf}
Jeong~Joon Park, Peter Florence, Julian Straub, Richard Newcombe, and Steven Lovegrove.
\newblock Deepsdf: Learning continuous signed distance functions for shape representation.
\newblock In \emph{2019 IEEE/CVF conference on computer vision and pattern recognition (CVPR)}, pages 165--174. IEEE, 2019.

\bibitem[Ren et~al.(2025)Ren, Shen, Huang, Ling, Lu, Nimier-David, M{\"u}ller, Keller, Fidler, and Gao]{ren2025gen3c}
Xuanchi Ren, Tianchang Shen, Jiahui Huang, Huan Ling, Yifan Lu, Merlin Nimier-David, Thomas M{\"u}ller, Alexander Keller, Sanja Fidler, and Jun Gao.
\newblock Gen3c: 3d-informed world-consistent video generation with precise camera control.
\newblock In \emph{2025 IEEE/CVF Conference on Computer Vision and Pattern Recognition (CVPR)}, pages 6121--6132. IEEE, 2025.

\bibitem[Szymanowicz et~al.(2026)Szymanowicz, Chen, Wang, Rupprecht, and Vedaldi]{szymanowicz2026lagernvs}
Stanislaw Szymanowicz, Minghao Chen, Jianyuan Wang, Christian Rupprecht, and Andrea Vedaldi.
\newblock Lagernvs: Latent geometry for fully neural real-time novel view synthesis.
\newblock In \emph{Proceedings of the IEEE/CVF Conference on Computer Vision and Pattern Recognition}, pages 15443--15453, 2026.

\bibitem[Tang et~al.(2024)Tang, Nie, Markhasin, Dai, Thies, and Nie{\ss}ner]{tang2024diffuscene}
Jiapeng Tang, Yinyu Nie, Lev Markhasin, Angela Dai, Justus Thies, and Matthias Nie{\ss}ner.
\newblock Diffuscene: Denoising diffusion models for generative indoor scene synthesis.
\newblock In \emph{2024 IEEE/CVF Conference on Computer Vision and Pattern Recognition (CVPR)}, pages 20507--20518. IEEE, 2024.

\bibitem[Weber et~al.(2024)Weber, Holynski, Jampani, Saxena, Snavely, Kar, and Kanazawa]{weber2024nerfiller}
Ethan Weber, Aleksander Holynski, Varun Jampani, Saurabh Saxena, Noah Snavely, Abhishek Kar, and Angjoo Kanazawa.
\newblock Nerfiller: Completing scenes via generative 3d inpainting.
\newblock In \emph{2024 IEEE/CVF Conference on Computer Vision and Pattern Recognition (CVPR)}, pages 20731--20741. IEEE, 2024.

\bibitem[Xiang et~al.(2026)Xiang, Shen, Li, Ren, Zhang, Zhao, Liu, Feng, Wang, and Dai]{xiang2026rng}
Mochu Xiang, Zhelun Shen, Xuesong Li, Jiahui Ren, Jing Zhang, Chen Zhao, Shanshan Liu, Haocheng Feng, Jingdong Wang, and Yuchao Dai.
\newblock Rng: A unified transformer for complete 3d modeling from partial observations.
\newblock \emph{arXiv preprint arXiv:2603.01194}, 2026.

\bibitem[Xie et~al.(2026)Xie, Chen, Yu, Shen, and Xu]{xie2026plangs}
Wenxiang Xie, Anpei Chen, Haoming Yu, Yujun Shen, and Weiwei Xu.
\newblock Plan{GS}: Active 3d gaussian reconstruction with real-time planning.
\newblock In \emph{Conference on Computer Vision and Pattern Recognition 2026}, 2026.

\bibitem[Xu et~al.(2026{\natexlab{a}})Xu, Zhu, Zhu, He, Lu, Wang, and Zhang]{xu2026patchscene}
Qingdong Xu, Jiajun Zhu, Shilin Zhu, Xinjing He, Chao Lu, Huanran Wang, and Jiyao Zhang.
\newblock Patchscene: Patch-based voxel diffusion for large-scale scene completion.
\newblock \emph{arXiv preprint arXiv:2606.03915}, 2026{\natexlab{a}}.

\bibitem[Xu et~al.(2026{\natexlab{b}})Xu, Gan, Gu, Li, Zhan, and Pfister]{xu2026area3d}
Tianling Xu, Shengzhe Gan, Leslie Gu, Yuelei Li, Fangneng Zhan, and Hanspeter Pfister.
\newblock Area3d: Active reconstruction agent with unified feed-forward 3d perception and vision-language guidance.
\newblock In \emph{Proceedings of the IEEE/CVF Conference on Computer Vision and Pattern Recognition}, pages 37133--37142, 2026{\natexlab{b}}.

\bibitem[Xu et~al.(2009)Xu, Fern, and Yoon]{xu2009learning}
Yuehua Xu, Alan Fern, and Sungwook Yoon.
\newblock Learning linear ranking functions for beam search with application to planning.
\newblock \emph{Journal of Machine Learning Research}, 10\penalty0 (7), 2009.

\bibitem[Xu et~al.(2025)Xu, Jin, Wu, Zhao, Zhang, Zhao, Gao, Gan, and Ding]{xu2025hgs}
Zijun Xu, Rui Jin, Ke Wu, Yi Zhao, Zhiwei Zhang, Jieru Zhao, Fei Gao, Zhongxue Gan, and Wenchao Ding.
\newblock Hgs-planner: Hierarchical planning framework for active scene reconstruction using 3d gaussian splatting.
\newblock In \emph{2025 IEEE International Conference on Robotics and Automation (ICRA)}, pages 14161--14167. IEEE, 2025.

\bibitem[Yamauchi(1997)]{yamauchi1997frontier}
Brian Yamauchi.
\newblock A frontier-based approach for autonomous exploration.
\newblock In \emph{Proceedings 1997 IEEE International Symposium on Computational Intelligence in Robotics and Automation CIRA'97.'Towards New Computational Principles for Robotics and Automation'}, pages 146--151. IEEE, 1997.

\bibitem[Zhang et~al.(2025)Zhang, Zhao, Yang, Li, Meng, Xu, Chen, Wei, Gu, and Sun]{zhang2025distilling}
Shengyuan Zhang, An Zhao, Ling Yang, Zejian Li, Chenye Meng, Haoran Xu, Tianrun Chen, AnYang Wei, Perry~Pengyun Gu, and Lingyun Sun.
\newblock Distilling diffusion models to efficient 3d lidar scene completion.
\newblock In \emph{2025 IEEE/CVF International Conference on Computer Vision (ICCV)}, pages 5007--5016. IEEE, 2025.

\bibitem[Zhang et~al.(2026)Zhang, Xu, and Zhang]{zhang2026peering}
Zhengquan Zhang, Feng Xu, and Mengmi Zhang.
\newblock Peering into the unknown: Active view selection with neural uncertainty maps for 3d reconstruction.
\newblock In \emph{International Conference on Learning Representations}, pages 85781--85801, 2026.

\bibitem[Zheng et~al.(2026)Zheng, Shi, He, Jiang, and Wang]{zheng2026trace}
Ziyue Zheng, Linli Shi, Bingkun He, Wen Jiang, and Ziyun Wang.
\newblock Trace: Ergodic trajectory optimization for active scene reconstruction.
\newblock \emph{arXiv preprint arXiv:2608.02304}, 2026.

\bibitem[Zhu et~al.(2026)Zhu, Sell{\'a}n, and Terenin]{zhu2026bayesian}
Jingsen Zhu, Silvia Sell{\'a}n, and Alexander Terenin.
\newblock A bayesian approach for task-specific next-best-view selection with uncertain geometry.
\newblock \emph{arXiv preprint arXiv:2605.05095}, 2026.

\end{thebibliography}
}

\clearpage
\maketitlesupplementary
\pdfbookmark[0]{Supplementary Material}{supplementary}
\appendix

\setcounter{figure}{0}
\setcounter{table}{0}
\setcounter{equation}{0}
\renewcommand{\theHfigure}{supp.\arabic{figure}}
\renewcommand{\theHtable}{supp.\arabic{table}}
\renewcommand{\theHequation}{supp.\arabic{equation}}
\renewcommand{\thefigure}{S\arabic{figure}}
\renewcommand{\thetable}{S\arabic{table}}
\renewcommand{\theequation}{S\arabic{equation}}

\section*{Overview}
\label{sec:supp_overview}

This supplementary material provides additional implementation details, experimental results, planning analyses, and failure case discussions for Seen2Map:
\begin{itemize}
    \item \textbf{Additional Implementation Details (\cref{sec:supp_implementation}):} We detail frustum aggregation, current-map visibility conditioning, flow sampling and training, map-constrained depth decoding, and sample-wise joint-coverage replanning.
    \item \textbf{Additional Experiments (\cref{sec:supp_experiments}):} We describe the evaluation metrics and provide per-scene quantitative results, surface coverage curves, and qualitative exploration visualizations on Macarons++ and MP3D.
    \item \textbf{Further Analysis (\cref{sec:supp_further_analysis}):} We examine the exploration quality--latency trade-off across hypothesis counts ($K\in\{1,2,4,8\}$) and analyze planning depths from one to five steps.
    \item \textbf{Failure Case Analysis (\cref{sec:supp_failure_cases}):} We analyze representative outdoor and indoor exploration cases, highlighting the challenges of balancing short-horizon coverage gains with long-range exploration objectives.
    \item \textbf{Supplementary Video:} We provide a supplementary video showcasing live exploration rollouts and progressive 3D mapping.
\end{itemize}

\section{Additional Implementation Details}
\label{sec:supp_implementation}

\subsection{Frustum Aggregation}
\label{sec:supp_frustum}

\noindent\textbf{Candidate-aligned ray sampling.}
At periodic refresh steps $t_r=10\lfloor t/10\rfloor$, the partial TSDF map $P_{t_r}$ is converted into a block-aggregated volume paired with a spatial validity mask and encoded by the 3D VAE into a deterministic latent mean $\mu_{t_r}$. Within each 10-step refresh interval, $\mu_{t_r}$ serves as a shared volumetric scene representation and is projected along the current candidate viewpoints' viewing rays at every planning step $t$.

For a candidate pose $c$ with camera center $\mathbf o_c$, we cast a $64\times114$ grid of camera rays. Along each ray $r$ with unit direction $\mathbf d_r$ and sampling extent $t_{\mathrm{cap},r}$, we place $J=32$ uniform midpoint samples ($j=1,\ldots,J$) and query the latent volume via zero-padded trilinear interpolation:
\begin{equation}
\begin{aligned}
\mathbf p_{r,j}&=\mathbf o_c+s_{r,j}\mathbf d_r,\qquad
s_{r,j}=t_{\mathrm{cap},r}\frac{j-\frac12}{J},\\
\mathbf h_{r,j}&=\operatorname{TriInterp}(\mu_{t_r},\mathbf p_{r,j}).
\end{aligned}
\label{eq:supp_ray_features}
\end{equation}
Each sample is augmented with a binary validity indicator $v_{r,j}\in\{0,1\}$, obtained via nearest-neighbor lookup of the latent validity mask and gated by an in-bounds indicator for $\mathbf p_{r,j}$ to demarcate supported latent regions along the ray.

\noindent\textbf{Ray feature aggregation.}
Concatenating $v_{r,j}$ with the 16-channel latent feature $\mathbf h_{r,j}$ yields a $17\times32$ sequence per ray, which is mapped into a compact ray descriptor by a shared 1D Frustum Aggregator:
\begin{equation}
\mathbf f_r=\mathcal A_{\mathrm{frustum}}\!\left(
\big\{[\mathbf h_{r,j};v_{r,j}]\big\}_{j=1}^{32}\right),
\quad \mathbf f_r\in\mathbb R^{64}.
\label{eq:supp_frustum_aggregation}
\end{equation}
Specifically, $\mathcal A_{\mathrm{frustum}}$ applies three 1D convolutional layers (kernel size 3, SiLU activations, strides 1, 2, and 2) to produce a $64\times8$ feature map, followed by flattening and a linear projection ($512\rightarrow64$). Reshaping $\{\mathbf f_r\}$ onto the $64\times114$ image grid forms the pose-specific 3D prior $F_r$, directly conditioning the 2D flow network without dense 3D voxel decoding.

\noindent\textbf{Current-map visibility conditioning.}
To incorporate exact local map constraints at step $t$, we pair $F_r$ with an 11-channel visibility tensor $G_r$ extracted from the current partial map $P_t$. The channels of $G_r$ encode: (i) a three-way ray-class one-hot indicator (\textsc{EMPTY}, \textsc{KNOWN}, \textsc{UNKNOWN}); (ii) four distances and extents normalized by $t_{\mathrm{cap},r}$ (the known first-surface distance, first and last unknown-sample locations, and total unknown interval length); (iii) the count of disjoint unknown intervals clipped at three; and (iv) three geometric attributes (vertical ray-direction component, camera height, and $\log t_{\mathrm{cap},r}$).

Zero-padding the $64\times114$ ray grid to width 128 for the 2D flow U-Net and appending a binary column-validity mask $M_r$ (set to 1 on the 114 active columns and 0 on the 14 padded columns) yields the 76-channel conditioning input:
\begin{equation}
C_c=[F_r;G_r;M_r],\qquad 64+11+1=76.
\label{eq:supp_condition}
\end{equation}
In addition to $G_r$, the binary unknown-ray mask $M_{\mathrm{unk}}$ and ordered unknown-sample distances $U_r$ are updated from $P_t$ at every exploration step to enforce map consistency during sampling and decoding.

\subsection{Flow Sampling and Training}
\label{sec:supp_sampling_training}

\noindent\textbf{Supervised unknown-ray targets.}
For rays intersecting unobserved space, the two-channel target $(b_r,y_r)$ parameterizes surface-hit occurrence and normalized intersection depth. When the ground-truth first intersection occurs at the zero-indexed $\rho_r$-th sample among $n_u$ unknown samples, the target is assigned $b_r=+1$ and $y_r=2(\rho_r+\frac12)/n_u-1$; when the ray traverses the unknown interval without hitting a surface, the target is $(b_r,y_r)=(-1,1)$. Rays with indeterminate ground-truth visibility (e.g., occluded, near-clipped, or non-\textsc{UNKNOWN} first hits) are assigned $b_r=0$ and excluded via the supervision mask
\begin{equation}
m_r=\mathbf{1}\!\left[M_{\mathrm{unk},r}=1 \;\land\; b_r\neq 0\right],
\label{eq:supp_supervision_mask}
\end{equation}
allowing the flow-matching loss to jointly supervise both surface hits ($b_r=+1$) and confirmed free-space pass-throughs ($b_r=-1$).

\noindent\textbf{Sampling future first-surface observations.}
At inference, we draw $K=4$ Gaussian noise tensors and integrate the conditional velocity field $F_\theta$ over $N=10$ Euler steps ($\Delta\tau=1/N$, $\tau_i=i/N$):
\begin{equation}
\begin{aligned}
\mathbf x_0^{(k)}&=\boldsymbol\epsilon^{(k)}\odot M_{\mathrm{unk}},
\quad \boldsymbol\epsilon^{(k)}\sim\mathcal N(0,I),\\
\mathbf x_{i+1}^{(k)}&=\big[\mathbf x_i^{(k)}+\Delta\tau\,
F_\theta([\mathbf x_i^{(k)};C_c],\tau_i)\big]\odot M_{\mathrm{unk}}.
\end{aligned}
\label{eq:supp_euler}
\end{equation}
Reapplying $M_{\mathrm{unk}}$ after each step restricts state evolution exclusively to rays containing unobserved intervals. Within each 10-step latent refresh block, the initial noise set $\{\boldsymbol\epsilon^{(k)}\}_{k=1}^{K}$ is sampled once and shared across all candidate poses and planning steps, providing consistent sample-index pairing for two-view trajectory evaluation.

\noindent\textbf{Map-constrained depth decoding.}
Let $U_r=\{u_{r,0},\ldots,u_{r,n_u-1}\}$ denote the ordered distances of unknown samples preceding any known first surface. A generated prediction is decoded into a new surface hit when $n_u>0$, $\hat b_r>0$, and $\hat y_r<1$, mapping its normalized coordinate to a discrete sample index via
\begin{equation}
\begin{aligned}
\hat a_r&=\operatorname{clip}\!\left(
\frac{\hat y_r+1}{2},0,1-10^{-6}\right),\\
\hat\rho_r&=\left\lfloor n_u\hat a_r\right\rfloor,
\qquad \hat t_r=u_{r,\hat\rho_r}.
\end{aligned}
\label{eq:supp_depth_decode}
\end{equation}
Predictions with $\hat b_r\le 0$ or $\hat y_r\ge 1$ indicate no new surface intersection, preserving the existing first-surface distance or no-hit status from $P_t$. Restricting decoded depths strictly to $U_r$ guarantees that all generated observations respect verified free space and previously mapped surfaces.

\noindent\textbf{Sample-wise joint-coverage replanning.}
Each decoded depth map is back-projected into 3D space, retaining points inside the planning domain that lie farther than $\epsilon_{\mathrm{cov}}=1.0$ from existing surfaces (approximated using a 10\% subsample of observed surface points). Novel points are aggregated into $1.0$-unit spatial coverage cells weighted by $w(z)=\min\{(z/z_0)^2,1\}$, keeping the maximum weight per cell. For each reachable two-step candidate pair, the planner computes the weighted spatial union of novel cells per sample index $k$ and averages the union scores across $K$. First-step candidates are ranked by their maximum two-view union score (falling back to single-view coverage if no second view is reachable); only the optimal first viewpoint is executed, and $P_t$ is updated exclusively with the newly acquired real depth frame.

\noindent\textbf{Joint training and latent regularization.}
The network is trained end-to-end with partial-map reconstruction, KL regularization, and conditional flow-matching losses. During training, the 3D VAE decoder reconstructs $P_t$ from reparameterized samples $\mathbf z=\mu+\sigma\odot\boldsymbol\epsilon_z$ ($\boldsymbol\epsilon_z\sim\mathcal N(0,I)$) under weight $\lambda_{\mathrm{rec}}=1$, combining class-balanced cross-entropy across (\textsc{EMPTY}, \textsc{UNKNOWN}, \textsc{BAND}) with an $L_1$ signed-distance loss on \textsc{BAND} blocks. Meanwhile, the flow-matching branch conditions on the deterministic mean $\mu$, allowing flow supervision gradients to jointly optimize the 3D encoder alongside reconstruction. Invalid latent cells are masked out from the KL divergence:
\begin{equation}
\mathcal L_{\mathrm{KL}}=
\frac{1}{2C|\mathcal V|}
\sum_{u\in\mathcal V}\sum_{q=1}^{C}
\left(\mu_{u,q}^{2}+\sigma_{u,q}^{2}
-\log\sigma_{u,q}^{2}-1\right),
\label{eq:supp_kl_normalization}
\end{equation}
where $|\mathcal V|$ is the per-state count of valid latent cells, averaged across the batch. Over zero-indexed training iterations $s$, the KL weight follows a linear warmup schedule:
\begin{equation}
\beta(s)=0.02\,\min\!\left(1,\frac{s+1}{5000}\right).
\label{eq:supp_kl_schedule}
\end{equation}

\section{Additional Experiments}
\label{sec:supp_experiments}

\begin{table*}[t]
    \caption{\textbf{Per-scene early-stage exploration efficiency on unseen benchmarks.} We report $\mathrm{AUC}@20$ ($\times 100$, higher is better) averaged over shared starting viewpoints across six unseen Macarons++ scenes and 12 MP3D validation floors. Bold and underlined values denote the best and second-best results per row, respectively; dashes indicate unavailable results.}
    \label{tab:per_scene_auc20}
    \centering
    \small
    \setlength{\tabcolsep}{6pt}
    \renewcommand{\arraystretch}{1.10}

    \begin{tabular*}{0.9\textwidth}{@{\extracolsep{\fill}}lccccc@{}}
        \toprule
        \textbf{Scene}
        & \textbf{SCONE}
        & \textbf{MACARONS}
        & \textbf{FisherRF (Full)}
        & \textbf{MAGICIAN}
        & \textbf{Seen2Map\textsuperscript{Ours}} \\
        \midrule

        \multicolumn{6}{@{}l}{\textbf{(a) Outdoor: Macarons++ (100 steps)}} \\
        \addlinespace[3pt]

        Alhambra
        & 22.4 & 23.9 & 7.3 & \underline{24.3} & \textbf{28.7} \\
        Neuschwanstein
        & 20.7 & \underline{25.0} & 9.8 & 21.9 & \textbf{32.3} \\
        Eiffel Tower
        & 33.2 & \underline{36.1} & 20.9 & 34.0 & \textbf{47.4} \\
        Manhattan Bridge
        & 33.1 & \underline{39.1} & 13.7 & 29.5 & \textbf{45.7} \\
        Barts
        & \underline{53.9} & 43.2 & 25.5 & 41.5 & \textbf{60.4} \\
        Sestino Museum
        & 27.4 & \underline{31.2} & 17.3 & 28.9 & \textbf{45.1} \\
        \cmidrule(lr){1-6}
        \textit{Mean}
        & 31.8 & \underline{33.1} & 15.8 & 30.0 & \textbf{43.2} \\
        \addlinespace[5pt]
        \midrule
        \multicolumn{6}{@{}l}{\textbf{(b) Indoor: MP3D (150 steps)}} \\
        \addlinespace[3pt]
        2azQ1 L0
        & \underline{6.1} & \textcolor{gray}{--} & 3.5 & 5.3 & \textbf{7.2} \\
        2azQ1 L1
        & \underline{13.7} & \textcolor{gray}{--} & 10.8 & 11.8 & \textbf{13.8} \\
        QUCTc L0
        & \textbf{13.5} & \textcolor{gray}{--} & 5.1 & 11.7 & \underline{13.0} \\
        QUCTc L1
        & \textbf{4.6} & \textcolor{gray}{--} & 4.1 & 4.1 & \underline{4.5} \\
        TbHJr L0
        & \textbf{15.9} & \textcolor{gray}{--} & 6.0 & \underline{14.8} & 13.4 \\
        TbHJr L1
        & 14.8 & \textcolor{gray}{--} & 8.8 & \underline{17.5} & \textbf{19.1} \\
        TbHJr L2
        & \underline{11.7} & \textcolor{gray}{--} & 7.0 & 11.4 & \textbf{13.7} \\
        Z6MFQ L0
        & \underline{6.7} & \textcolor{gray}{--} & 4.7 & 5.8 & \textbf{9.4} \\
        oLBMN L0
        & \underline{16.6} & \textcolor{gray}{--} & 9.0 & 14.5 & \textbf{17.1} \\
        oLBMN L1
        & \underline{23.8} & \textcolor{gray}{--} & 13.2 & 19.7 & \textbf{25.1} \\
        oLBMN L2 (Scene 1)
        & \textbf{12.5} & \textcolor{gray}{--} & 5.9 & 9.4 & \underline{11.0} \\
        oLBMN L3
        & \underline{17.1} & \textcolor{gray}{--} & 10.4 & 14.2 & \textbf{17.2} \\
        \cmidrule(lr){1-6}
        \textit{Mean}
        & \underline{13.1} & \textcolor{gray}{--} & 7.4 & 11.7 & \textbf{13.7} \\
        \bottomrule
    \end{tabular*}
\end{table*}

\begin{figure*}[t]
    \centering
    \includegraphics[width=0.93\textwidth]{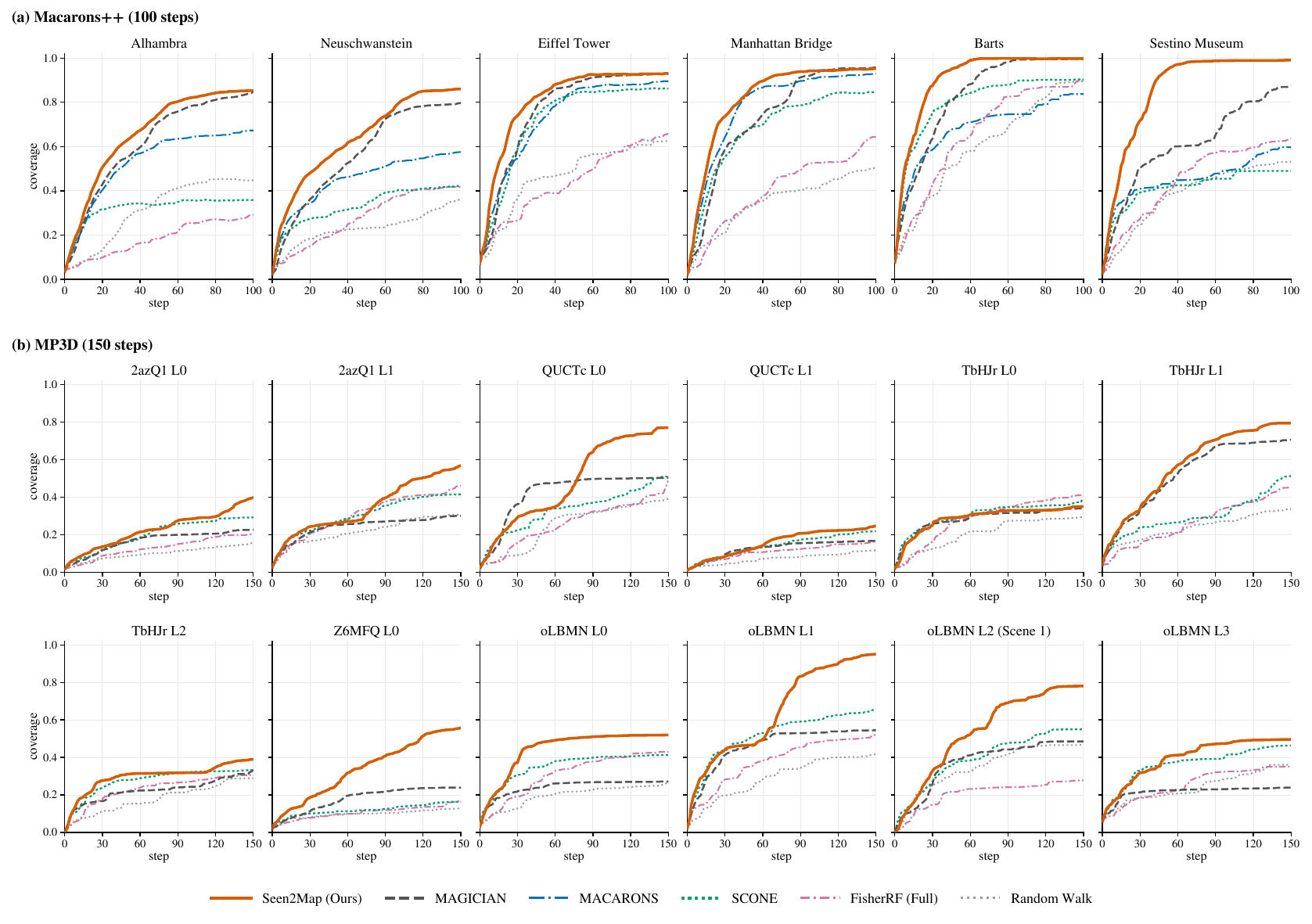}
    \caption{\textbf{Per-scene surface coverage curves on unseen outdoor and indoor benchmarks.} (a) Surface coverage over 100 exploration steps on six unseen Macarons++ scenes. (b) Surface coverage over 150 exploration steps on 12 MP3D validation floors. Each curve is averaged over five shared starting viewpoints per outdoor scene and two per indoor floor. We compare Seen2Map (Ours) against MAGICIAN, MACARONS, SCONE, FisherRF (Full), and Random Walk where available. Across both domains, Seen2Map consistently accelerates early-stage surface discovery and maintains strong coverage throughout the exploration horizon.}
    \label{fig:per_scene_coverage_curves}
\end{figure*}

\subsection{Exploration Metrics}
\label{sec:exp_metrics}

\noindent\textbf{Surface Coverage and AUC.} We evaluate active 3D mapping performance using surface coverage (Cov) and the normalized area under the coverage curve (AUC). Surface coverage measures the fraction of scene surfaces observed during exploration, with $\mathrm{Cov}@T$ denoting the coverage achieved after $T$ exploration steps. To evaluate exploration efficiency throughout a trajectory, we compute the normalized area under the coverage curve using trapezoidal integration:
\begin{equation}
\mathrm{AUC}@T = \frac{1}{T}\sum_{t=1}^{T}\frac{\mathrm{Cov}_{t-1}+\mathrm{Cov}_{t}}{2}.
\label{eq:supp_auc}
\end{equation}
While $\mathrm{Cov}@T$ measures coverage at a particular exploration step, $\mathrm{AUC}@T$ captures how quickly surfaces are discovered throughout the exploration horizon. We emphasize $\mathrm{AUC}@20$ to assess early-stage exploration, while also reporting longer-horizon AUC and final coverage. For readability, the per-scene $\mathrm{AUC}@20$ values in \cref{tab:per_scene_auc20} are multiplied by 100.

\noindent\textbf{Prediction Quality.} We evaluate generated future-depth predictions using Hit F1 and Energy Score. Hit F1 measures whether the model correctly predicts a new surface intersection within previously unobserved regions. Positive labels correspond to rays whose ground-truth first surface lies in unknown space, while negative labels indicate no new surface intersection within that region. Rays without valid ground-truth labels are excluded. Precision, recall, and F1 are computed from aggregated hit predictions across generated samples and candidate viewpoints within each planning state, and the resulting F1 scores are averaged across states:
\begin{equation}
\mathrm{Hit\ F1} = \frac{2\,\mathrm{Precision}\,\mathrm{Recall}}{\mathrm{Precision}+\mathrm{Recall}}.
\label{eq:supp_hit_f1}
\end{equation}

\noindent\textbf{Energy Score.} We use Energy Score to evaluate the distribution of predicted future observations. For each candidate viewpoint, we form a vector of unknown-space traversal lengths over rays with valid ground-truth labels. A no-hit prediction is assigned the full length of the sampled unknown region. Let $\mathbf{y}$ denote the ground-truth traversal-length vector, $\{\hat{\mathbf{y}}^{(k)}\}_{k=1}^{K}$ the generated predictions, and $\mathcal{R}$ the set of evaluated rays. We define the distance between two vectors using the root-mean-square error:
\begin{equation}
D_{\mathcal{R}}(\mathbf{a},\mathbf{b}) = \sqrt{\frac{1}{|\mathcal{R}|}\sum_{r\in\mathcal{R}}(a_r-b_r)^2}.
\label{eq:supp_es_distance}
\end{equation}
For $K\geq 2$, we compute the fair Energy Score estimator:
\begin{equation}
\begin{aligned}
\widehat{\mathrm{ES}} ={}& \frac{1}{K}\sum_{k=1}^{K}D_{\mathcal{R}}(\hat{\mathbf{y}}^{(k)},\mathbf{y})\\
&-\frac{1}{K(K-1)}\sum_{i<j}D_{\mathcal{R}}(\hat{\mathbf{y}}^{(i)},\hat{\mathbf{y}}^{(j)}).
\end{aligned}
\label{eq:supp_energy_score}
\end{equation}
For $K=1$, the pairwise term is omitted, reducing the score to the RMS prediction error. Energy Scores are computed for individual candidate viewpoints and then averaged across viewpoints and planning states. The first term evaluates agreement with the ground truth, while the second accounts for diversity among generated hypotheses. This metric is particularly relevant to active mapping because previously unobserved regions may admit multiple plausible future surface observations. Energy Score evaluates the quality of this predictive distribution rather than a single deterministic estimate, with lower values indicating better performance.

\noindent\textbf{Planning Latency.} We measure planning-decision latency as the time required to evaluate candidate viewpoints and select the next exploration action. Median latency characterizes the typical computational cost of each planning configuration. We examine planning latency together with AUC and final coverage to evaluate the relationship between exploration performance and computational efficiency.

\begin{figure*}[t]
    \centering
    \includegraphics[width=0.93\textwidth]{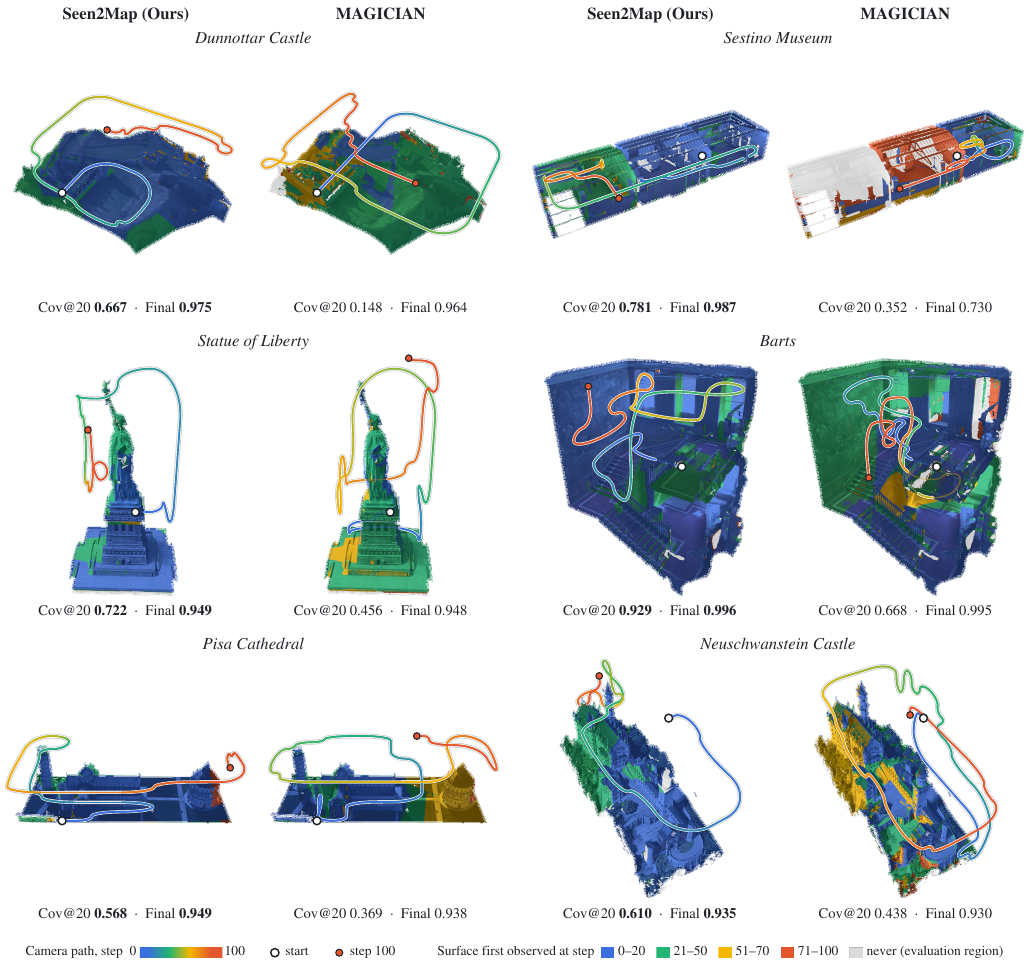}
    \caption{\textbf{Qualitative comparisons of exploration trajectories and surface discovery on Macarons++.} We compare Seen2Map (Ours) and MAGICIAN across six representative scenes over 100 exploration steps. Colored paths trace camera movement from the starting pose (white circle) to the final pose (orange dot), while scene surfaces are colored by first-observation step interval (gray denotes unobserved evaluation regions). $\mathrm{Cov}@20$ and $\mathrm{Final}$ report surface coverage at steps 20 and 100, respectively, showing that Seen2Map achieves higher early-stage and final coverage across all six scenes.}
    \label{fig:outdoor_trajectory_comparison}
\end{figure*}

\subsection{Quantitative Results}
\label{sec:quantitative_results}

We further provide per-scene quantitative evaluations across individual outdoor landmarks and indoor building floors to assess exploration behavior under diverse spatial geometries. \Cref{tab:per_scene_auc20} reports $\mathrm{AUC}@20$ across six unseen Macarons++ scenes and 12 MP3D validation floors under shared starting viewpoints, while \cref{fig:per_scene_coverage_curves} illustrates the complete surface coverage trajectories over 100 steps on Macarons++ and 150 steps on MP3D.

On Macarons++, Seen2Map ranks first across all six unseen outdoor scenes, achieving a mean $\mathrm{AUC}@20$ of 43.2 compared with 33.1 for MACARONS and 30.0 for MAGICIAN. The largest gains appear on scenes with substantial vertical extent or occluded opposite facades, such as Eiffel Tower (47.4 vs.\ 36.1) and Sestino Museum (45.1 vs.\ 31.2), where generative 3D priors anticipate unseen upper structures and rear building faces from sparse initial views, guiding the agent directly toward elevated panoramic viewpoints. On MP3D, Seen2Map leads on eight of the 12 validation floors and achieves the highest overall mean of 13.7 (versus 13.1 for SCONE and 11.7 for MAGICIAN), while ranking second on three of the remaining four floors. Because indoor environments are divided into separate rooms connected by narrow doorways, early exploration speed depends strongly on whether the initial pose directly faces an open doorway, resulting in greater variation across individual floors.

The full trajectories in \cref{fig:per_scene_coverage_curves} corroborate these findings across the entire exploration budget. On outdoor scenes, Seen2Map establishes an immediate coverage advantage within the initial steps; on geometrically complex landmarks, this margin persists throughout the 100-step budget, whereas simpler structures naturally saturate toward the end of exploration. Across MP3D floors, coverage gains emerge progressively as the agent traverses room-to-room transitions, confirming that generative surface prediction accelerates geometric discovery across both open outdoor structures and compartmentalized indoor layouts.

\begin{figure*}[t]
    \centering
    \includegraphics[width=\textwidth]{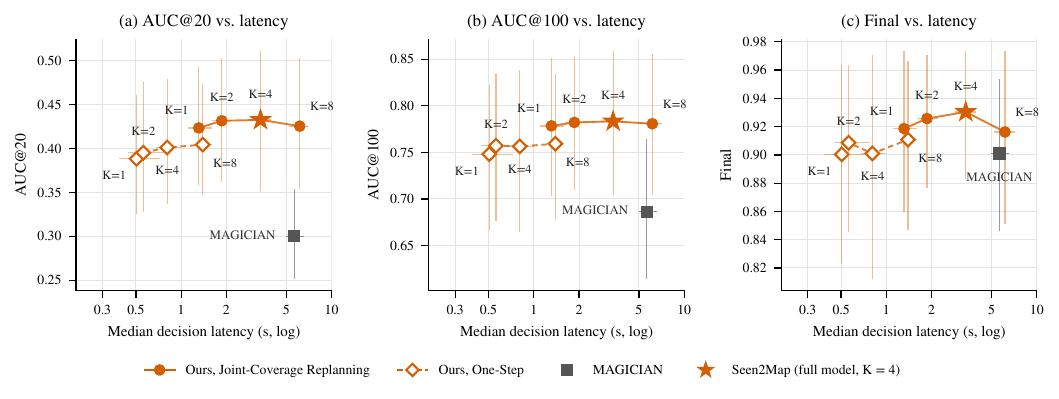}
    \caption{\textbf{Exploration performance versus planning latency on Macarons++.} Panels (a)--(c) plot $\mathrm{AUC}@20$, $\mathrm{AUC}@100$, and final surface coverage against median decision latency (log scale) for One-Step Coverage and Joint-Coverage Replanning across $K\in\{1,2,4,8\}$ generated hypotheses, alongside MAGICIAN. Horizontal and vertical bars indicate variability across runs. The default Seen2Map configuration (star, $K=4$) outperforms MAGICIAN across all three exploration metrics while achieving substantially lower planning latency.}
    \label{fig:planning_latency_tradeoff}
\end{figure*}

\begin{figure*}[t]
    \centering
    \includegraphics[width=\textwidth]{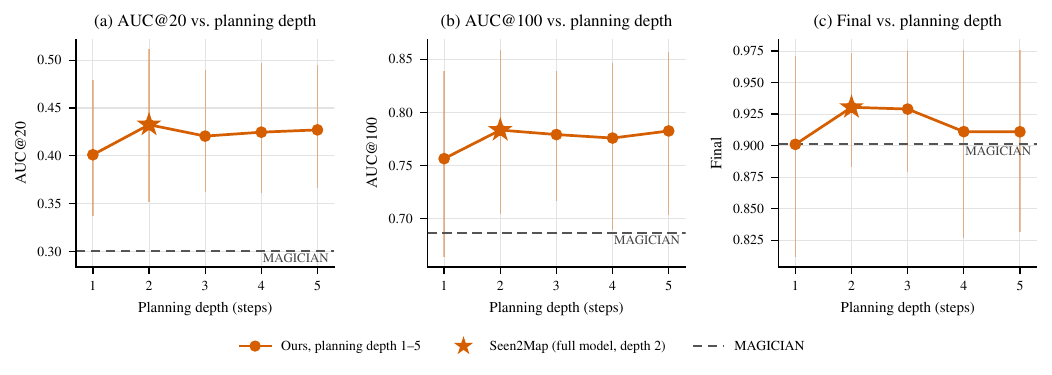}
    \caption{\textbf{Ablation of planning depth on Macarons++.} Panels (a)--(c) evaluate planning horizons from 1 to 5 steps on $\mathrm{AUC}@20$, $\mathrm{AUC}@100$, and final surface coverage. Orange circles denote Seen2Map (with the star marking the default depth-2 configuration), gray dashed lines indicate MAGICIAN baselines, and vertical error bars show variability across runs. A two-step lookahead horizon achieves peak performance across all three metrics.}
    \label{fig:planning_depth_ablation}
\end{figure*}

\begin{figure*}[t]
    \centering
    \includegraphics[width=\textwidth]{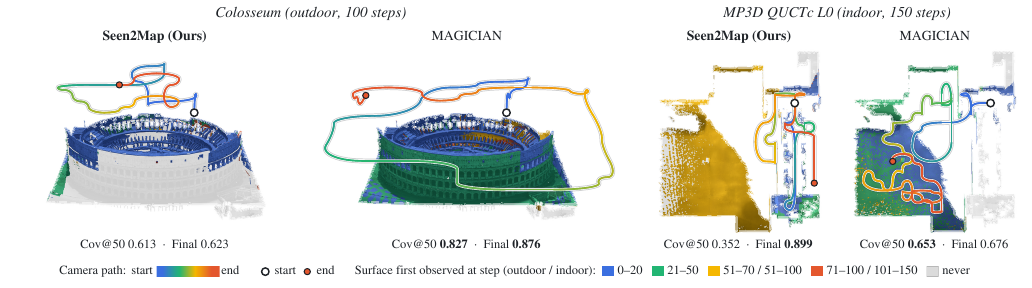}
    \caption{\textbf{Failure cases under unfavorable starting points.} Despite stronger average performance across both benchmarks, locally constrained starting poses (white circles) can limit short-horizon lookahead. On \textbf{Colosseum} (left), starting near one side causes two-step planning to favor immediate near-side surfaces over multi-step transit to the far facade ($\mathrm{Final}$: 0.623 vs.\ 0.876). On the \textbf{MP3D floor QUCTc L0} (right), starting inside a corridor delays entry into the larger room ($\mathrm{Cov}@50$: 0.352 vs.\ 0.653), though Seen2Map ultimately achieves much higher final coverage ($\mathrm{Final}$: 0.899 vs.\ 0.676).}
    \label{fig:failure_case_comparison}
\end{figure*}

\subsection{Qualitative Exploration Results}
\label{sec:qualitative_exploration_results}

\Cref{fig:outdoor_trajectory_comparison} presents qualitative comparisons between Seen2Map and MAGICIAN across six representative Macarons++ scenes over 100 exploration steps. For each scene, we visualize the camera trajectory alongside observed scene surfaces colored by their step interval of first discovery, paired with quantitative coverage at step 20 ($\mathrm{Cov}@20$) and step 100 ($\mathrm{Final}$).

Across all six landmarks, Seen2Map consistently achieves higher $\mathrm{Cov}@20$ than MAGICIAN. The largest early-stage gains appear on Dunnottar Castle (0.667 vs.\ 0.148) and Sestino Museum (0.781 vs.\ 0.352), followed by substantial margins on Statue of Liberty (0.722 vs.\ 0.456) and Barts (0.929 vs.\ 0.668). The surface-discovery intervals reveal clear differences in planning behavior: Seen2Map rapidly ascends to elevated panoramic viewpoints within the first 20 steps to capture primary structural facades (blue), whereas MAGICIAN spends early steps exploring local neighborhoods and relies on later intervals (green, yellow, and red) to uncover core geometry.

Over the full 100-step horizon, Seen2Map also maintains higher final coverage across every scene, with a particularly pronounced advantage on Sestino Museum (0.987 vs.\ 0.730) where MAGICIAN leaves an entire interior wing unobserved. On Dunnottar Castle, Statue of Liberty, Barts, Pisa Cathedral, and Neuschwanstein Castle, both methods converge to high final completeness ($\geq 0.93$), while Seen2Map captures the dominant scene geometry much earlier along its trajectory, reducing reliance on late-stage corrective sweeps.

\section{Further Analysis}
\label{sec:supp_further_analysis}

\subsection{Exploration Quality vs. Planning Latency}
\label{sec:quality_latency}

We further analyze the trade-off between exploration quality and per-step planning latency on Macarons++. \Cref{fig:planning_latency_tradeoff} evaluates One-Step Coverage and Joint-Coverage Replanning across varying hypothesis counts ($K\in\{1,2,4,8\}$) against MAGICIAN, plotting $\mathrm{AUC}@20$, $\mathrm{AUC}@100$, and final surface coverage as functions of median decision latency.

Across all evaluated hypothesis counts, Joint-Coverage Replanning consistently outperforms One-Step Coverage on all three exploration metrics, confirming the value of accounting for spatial overlap across consecutive viewpoints. Under the default $K=4$ setting, two-step joint-coverage evaluation boosts $\mathrm{AUC}@20$ from 0.401 to 0.432, $\mathrm{AUC}@100$ from 0.756 to 0.783, and final coverage from 0.901 to 0.930. Crucially, this default configuration dominates MAGICIAN in both exploration quality and planning efficiency, raising $\mathrm{AUC}@20$ (0.432 vs.\ 0.300), $\mathrm{AUC}@100$ (0.783 vs.\ 0.686), and final coverage (0.930 vs.\ 0.901), while cutting median decision latency by approximately 40\% (3.37\,s vs.\ 5.64\,s).

Under Joint-Coverage Replanning, performance improves steadily from $K=1$ to $K=4$ across $\mathrm{AUC}@20$, $\mathrm{AUC}@100$, and final coverage, whereas median decision latency grows nearly linearly with $K$. Beyond $K=4$, exploration quality saturates: increasing $K$ to $8$ yields no further gain while nearly doubling planning latency past MAGICIAN. We therefore adopt $K=4$ as our default configuration.

\subsection{Analysis of Planning Depth}
\label{sec:planning_depth_analysis}

We further investigate the effect of lookahead planning depth on exploration performance. \Cref{fig:planning_depth_ablation} extends the planning horizon from one to five steps on Macarons++, evaluating $\mathrm{AUC}@20$, $\mathrm{AUC}@100$, and final surface coverage, with MAGICIAN included as a reference.

Increasing the planning depth from one to two steps improves all three exploration metrics. The two-step configuration achieves the highest $\mathrm{AUC}@20$ (0.432) and final coverage (0.930) among the evaluated horizons. Further increasing the depth to three, four, or five steps provides no consistent additional gains, with $\mathrm{AUC}@100$ remaining comparable across deeper horizons and final coverage decreasing beyond depth three. These results highlight the benefit of jointly evaluating coverage across consecutive viewpoints and support the choice of two-step Joint-Coverage Replanning as the default strategy.

\section{Failure Case Analysis}
\label{sec:supp_failure_cases}

Although Seen2Map outperforms baselines on average across both benchmarks, we observe degraded performance from certain starting viewpoints and analyze these cases below. \Cref{fig:failure_case_comparison} presents two examples from outdoor and indoor environments, illustrating the challenges of balancing short-horizon coverage gains with longer-range exploration objectives.

In the indoor example, Seen2Map initially explores the corridor and nearby regions, while MAGICIAN reaches the larger unexplored area earlier. Consequently, Seen2Map achieves lower coverage at step 50 (0.352 vs.\ 0.653). However, Seen2Map subsequently expands its exploration into the larger region and achieves higher final coverage (0.899 vs.\ 0.676). This example illustrates how the exploration order from a particular starting viewpoint can affect early-stage coverage, even when substantial coverage is eventually achieved.

A related challenge appears on Colosseum, where Seen2Map primarily explores the upper and near-side regions before turning back, leaving substantial portions of the exterior facade unobserved. MAGICIAN follows a wider trajectory around the structure, achieving higher coverage at step 50 (0.827 vs.\ 0.613) and at the end of exploration (0.876 vs.\ 0.623). Our two-step Joint-Coverage Replanning evaluates coverage gains within a limited planning horizon, whereas reaching distant informative viewpoints may require several intermediate movements. These cases highlight the importance of incorporating longer-range exploration guidance alongside efficient local planning. Simply increasing the lookahead depth does not consistently improve performance (\cref{fig:planning_depth_ablation}), motivating more efficient approaches to balancing local coverage and long-range exploration.

\end{document}